%% file: main.tex
\documentclass{article}

 \PassOptionsToPackage{numbers, compress, sort}{natbib}

\usepackage[main, final]{neurips_2026}

\usepackage[utf8]{inputenc}
\usepackage[T1]{fontenc}

\usepackage[hidelinks]{hyperref}
\usepackage{url}
\usepackage{tcolorbox}
\tcbuselibrary{listings, breakable, skins}

\usepackage{amsmath}
\usepackage{amssymb}
\usepackage{amsthm}
\usepackage{amsfonts}
\usepackage{comment}
\usepackage{tikz}
\usetikzlibrary{positioning, calc, backgrounds, fit}
\usepackage{booktabs}
\usepackage{multirow}
\usepackage{makecell}
\usepackage{rotating}
\usepackage{adjustbox}

\usepackage{graphicx}
\usepackage{subcaption}
\usepackage{enumitem}
\usepackage{algorithm}
\usepackage{algorithmic}
\usepackage{ifthen}
\usepackage{mathtools}
\usepackage{placeins}
\usepackage{balance}
\usepackage{bbm}
\usepackage{soul}
\usepackage{microtype}
\usepackage{subcaption}
\usepackage{nicefrac}
\usepackage{xcolor}
\usetikzlibrary{arrows.meta,positioning,calc,fit,backgrounds}

\usepackage[capitalize, nameinlink]{cleveref}
\usepackage{thmtools, thm-restate}
\declaretheorem[style=plain]{definition, theorem, proposition, lemma}

\newtheorem{example}{Example}

\usepackage{tikz}
\usetikzlibrary{intersections}

\usepackage{cleveref}

\crefname{appendix}{Appendix}{Appendices}
\Crefname{appendix}{Appendix}{Appendices}

\definecolor{color1}{HTML}{D81B60}
\definecolor{color2}{HTML}{1E88E5}
\definecolor{color3}{HTML}{004D40}
\definecolor{color4}{HTML}{FFC107}

\newcommand{\G}{G}
\newcommand{\F}{F}
\newcommand{\U}{U}

\newcommand{\td}{\mathsf{td}}
\newcommand{\Bool}{\mathsf{Bool}}
\newcommand{\vv}{\mathbf{v}}

\newcommand{\fpool}{f_{\mathsf{pool}}}

\newcommand{\T}{\mathcal{T}}

\newcommand{\D}{\mathcal{D}}

\newcommand\algorithmicprocedure{\textbf{procedure}}
\newcommand{\algorithmicendprocedure}{\algorithmicend\ \algorithmicprocedure}
\makeatletter
\newcommand\PROCEDURE[3][default]{%
  \ALC@it
  \algorithmicprocedure\ \textsc{#2}(#3)%
  \ALC@com{#1}%
  \begin{ALC@prc}%
}
\newcommand\ENDPROCEDURE{%
  \end{ALC@prc}%
  \ifthenelse{\boolean{ALC@noend}}{}{%
    \ALC@it\algorithmicendprocedure
  }%
}

\newtcblisting{promptbox}[1][]{
  enhanced,
  breakable,
  colback=gray!6,
  colframe=gray!40,
  fonttitle=\bfseries\small,
  title=#1,
  listing only,
  listing options={
    basicstyle=\ttfamily\footnotesize,
    breaklines=true,
    keepspaces=true,
    columns=fullflexible,
    escapeinside={(*}{*)},   %
  },
  left=4pt, right=4pt, top=2pt, bottom=2pt,
}
\makeatother

\title{Logical Distillation of Transformer Encoders}

\author{%
  Matteo Forasassi\thanks{Corresponding authors. \href{https://github.com/MatteoForasassi/LogDist-Transformers}{Code available at \textcolor{blue}{https://github.com/MatteoForasassi/LogDist-Transformers}}} \\
  TU Wien, Vienna, Austria \\
  \texttt{matteo.forasassi@tuwien.ac.at} \\
  \And
  Thomas G\"{a}rtner \\
  TU Wien, Vienna, Austria \\
  \texttt{thomas.gaertner@tuwien.ac.at} \\
  \AND
  Thomas Lukasiewicz \\
  TU Wien, Vienna, Austria \\
  University of Oxford, UK. \\
  \texttt{thomas.lukasiewicz@tuwien.ac.at} \\
  \And
  Sagar Malhotra\footnotemark[1] \\
  TU Wien, Vienna, Austria \\
  \texttt{sagar.malhotra@tuwien.ac.at} \\
}

\begin{document}

\maketitle

\begin{abstract}
We present an algorithm that distills transformer encoders into logical formulas. Interpretable surrogates for transformers are important for safety and scientific knowledge discovery.
Recent work extracts sparse latent features from transformer activations, but these features alone do not express how information is composed across a sequence.
Building on theoretical connections between transformer expressivity and linear temporal logic (LTL), we introduce \emph{iterated temporal decision trees} (ITDTs), a model that can express any LTL formula as a sequence of decision trees.
Each decision tree builds on the previous ones, producing LTL formulas of increasing temporal depth.
Our algorithm distills a transformer encoder into an ITDT.
Empirically, our algorithm recovers succinct and accurate formulas on established LTL learning benchmarks and distills interpretable rules for multiple protein sequence datasets from ESM-2-T6, an established protein language model.

\end{abstract}

\input{Introduction}
\input{Background}
\input{Temporal_IDT}
\input{Learning}
\input{Experiments}

\appendix
\input{Appendix}

\end{document}

%% file: Introduction.tex
\section{Introduction}
We present a methodology for distilling a \emph{transformer encoder} model \citep{vaswani2017attention} into interpretable logical formulas.
Interpreting transformer models learned from real-world data is a fundamental objective for their safe deployment \citep{bereska2024mechanistic} and holds significant potential for scientific knowledge discovery \citep{adams2025from}.
However, transformer models are inherently black-box; their computed representations are neither human nor machine-readable \citep{wen2023transformers}.
Methods such as sparse autoencoders can reveal sparse, interpretable features, but they do not provide a systematic framework for expressing compositional rules that capture how features interact across context~\citep{huben2024sparse, gao2025scaling, marks2025sparse}.
Recent work has identified formal languages that transformers can express \citep{barcelo2024logical,Star_free,li2025characterizing}.
We draw insights from these results to devise a logic based model, and an algorithm to distill transformers into logical formulas.

Theoretical analyses of transformer expressivity \citep{barcelo2024logical, Star_free} show that transformer encoders can express \emph{linear temporal logic} (LTL) formulas \cite{ClGP99-Mc}. For a given LTL formula with temporal depth $k$, these works build a transformer encoder with $k$ layers, where the $i^{th}$ transformer layer allows expressing subformulas with temporal depth up to $i$.
Using these insights, we introduce a decision tree based model called \emph{iterated temporal decision tree (ITDT)}, and an algorithm for distilling it from transformers. An ITDT is a stack of decision trees whose decision variables are temporal formulas. Like the transformer constructions in \citet{barcelo2024logical}, each ITDT layer adds one unit of temporal depth. This shared layerwise structure lets us distill ITDTs from transformers: each transformer layer supervises one ITDT tree, and each later tree uses temporally enriched features from the previous tree.

We test ITDTs on an established benchmark for LTL specification learning \cite{10.1145/298595.298598,DBLP:conf/fmcad/NeiderG18, TACAS_Benchmark} and multiple real-world protein sequence datasets \cite{teufel_signalp_2022, rathore_toxinpred_2024, yi_acp-dl:_2019, wei_skipcpp-pred:_2017}. Our results show that when the ground-truth formula is in LTL, then the distillation procedure is able to learn an ITDT with almost no loss in accuracy. For protein sequence datasets, we distill a protein language model, ESM-2-T6 \cite{lin_evolutionary-scale_2023}, often with minimal loss in accuracy. Our ablations show that both layer-wise transformer supervision and temporal features are advantageous for ITDT learning. Finally, an LLM-as-expert analysis further shows that the learned rules are interpretable and broadly consistent with biochemical priors.

\section{Related Work}
\label{sec: related_work}
Our work primarily builds on formal analysis of transformer expressivity and is relevant to research in interpretability of neural networks.

\noindent

\textbf{Transformer expressivity.}
Multiple works have analyzed the expressivity of transformer encoders and their connection to formal languages
\citep{barcelo2024logical,Star_free,li2025characterizing,
DBLP:journals/tacl/Hahn20,DBLP:conf/acl/YaoPPN20,
DBLP:journals/jmlr/PerezBM21,DBLP:conf/icml/WeissGY21,
DBLP:journals/tacl/HaoAF22,DBLP:conf/acl/0001C22,
DBLP:conf/emnlp/BhattamishraAG20,DBLP:conf/icml/0001CP23}.
The inductive bias of ITDTs and our distillation algorithm
is guided by proof ideas from \citet{barcelo2024logical} and
\citet{Star_free}. Together, these works connect transformer encoders to
linear temporal logic (LTL)~\citep{ClGP99-Mc} and its counting extension,
LTL(C,+). They construct families of hard-attention transformer encoders
that recognize exactly the relevant LTL-definable languages and establish
a tight correspondence between transformer layers and temporal depth.
This layer-wise correspondence directly motivates the layered construction
of ITDTs. These results mainly concern hard-attention transformers, whereas practical encoders use soft attention. Recent work narrows this gap by showing that soft attention can simulate hard attention~\citep{journals/corr/abs-2412-09925} and express fragments of LTL~\citep{li2025characterizing}.

\textbf{Mechanistic Interpretability.}
Mechanistic interpretability (MI) seeks to explain neural-network behavior by
reverse-engineering internal components such as neurons, attention heads and circuits
\citep{olah2020zoom, elhage2021mathematical, bereska2024mechanistic}.
For transformers, MI includes attention-head analysis and pruning
\citep{clark2019what, michel2019sixteen}, interpretations of feed-forward
layers as key-value memories \citep{geva2021transformer}, and causal methods
such as activation patching, causal tracing, and circuit discovery
\citep{vig2020investigating, meng2022locating, wang2023interpretability}.
Recent sparse-probing and sparse-autoencoder methods identify interpretable
neurons or latent features, including in protein language models
\citep{gurnee2023finding, huben2024sparse, gao2025scaling, marks2025sparse,
adams2025from, Chon2026.05.29.727021, pmlr-v306-pomerants26a,
tsui2026protein}.
Our objective is complementary to that of MI.
MI describes the transformer rather than the data, whereas we distill a formula that identifies which sequence-level pattern drives a prediction.
Such a formula can be read directly by an expert and parsed, queried or manipulated using formal methods.

\textbf{Expressivity based interpretability.} The idea of using expressivity of the machine learning model for interpreting it has been extensively investigated in graph neural network literature \citep{ragno2025logic,morris2025sound,negishi2025wilting,pluska2024logical}. However, to the best of our knowledge no similar attempts have been made for transformers. The most relevant work to this paper in this domain is by \citet{pluska2024logical}. The key idea of creating iterated decision trees with increasing quantifier depth (resp. temporal depth) is inspired by their work. However, iterated decision trees in \cite{pluska2024logical} are limited to the logic of graph neural networks and cannot be ported to string data for transformers.
\noindent

%% file: Background.tex
\section{Background notation and results}
\label{sec: Background}
We use $[n]$ to denote the set $\{0,\ldots,n-1\}$.
An \emph{alphabet} is a set of symbols.
Given a finite alphabet $\Sigma$, a \emph{string} is an ordered sequence of symbols from $\Sigma$.
We write $\Sigma^{+}$ for the set of all finite non-empty strings over $\Sigma$.
Thus, any string $w\in\Sigma^{+}$ can be written as $w=w_0w_1\cdots w_{n-1}$ for some $n\ge 1$.
For $i\in[|w|]$, we write $(w,i)$ for the $i$-th position of $w$.
We will use Boolean connectives $\land,\lor$ and $\neg$ with their usual semantics.
Given a finite set of logical formulas $\Delta$, we will use the notation $\Bool(\Delta)$ to denote the \emph{Boolean closure} of $\Delta$, i.e., the smallest set of semantically distinct formulas containing $\Delta$ and closed under application of Boolean connectives.

\subsection{Linear temporal logic on strings}

We use LTL over finite non-empty strings. An LTL formula is recursively defined as follows:
\[
\varphi ::= p \mid \top \mid \neg\varphi
\mid (\varphi\land\varphi)
\mid X\varphi
\mid (\varphi U \varphi),
\qquad p\in\Sigma .
\]
Let $w=w_0\cdots w_{n-1}\in\Sigma^+$ and $i\in[n]$.
Atoms are interpreted by $(w,i)\models p$ iff $w_i=p$, and Boolean
connectives have their usual semantics. The next operator ($X$) is interpreted as follows:
\[
(w,i)\models X\varphi
\quad\text{iff}\quad
i+1<n \text{ and } (w,i+1)\models\varphi .
\]
We also use the until ($U$) operator:
\[
(w,i)\models \varphi U\psi
\quad\text{iff}\quad
\exists j\in[n]\,
\Big(i<j \land (w,j)\models\psi
\land \forall k\,(i\le k<j \Rightarrow (w,k)\models\varphi)\Big).
\]
A string satisfies $\varphi$, written $w\models\varphi$, iff $(w,0)\models\varphi$. Temporal depth \(\td(\varphi)\) is defined by
\(\td(p)=\td(\top)=0\), Boolean connectives preserve the maximum depth,
and \(X\) and \(U\) add one:
\[
\td(X\varphi)=1+\td(\varphi),\qquad
\td(\varphi U\psi)=1+\max\{\td(\varphi),\td(\psi)\}.
\]

In the following we provide an example of LTL formula evaluation on a string.

\begin{example}
\label{ex: LTL_Evaluation}
Let $\Sigma=\{p,q,r\}$ and let $w=\texttt{ppqrr}$.
Consider the formula
\[
\varphi := p \ U\ (q \lor Xr).
\]
Below, we evaluate $\varphi$ and all its subformulas at each position $(w,i)$ of $w$.
\[
\begin{array}{c|c|ccccc}
 & \td & 0 & 1 & 2 & 3 & 4\\
\hline
i &  & 0 & 1 & 2 & 3 & 4\\
w_i &  & p & p & q & r & r\\
\hline
r & 0 & 0 & 0 & 0 & 1 & 1\\
p & 0 & 1 & 1 & 0 & 0 & 0\\
q & 0 & 0 & 0 & 1 & 0 & 0\\
Xr & 1 & 0 & 0 & 1 & 1 & 0\\
q\lor Xr & 1 & 0 & 0 & 1 & 1 & 0\\
\hline
p\ U\ (q\lor Xr) & 2 & 1 & 1 & 0 & 0 & 0
\end{array}
\]
Since $(w,0) \models \varphi$, we have $w \models \varphi$.
We will often view formula evaluations at $(w,i)$ as features of position $i$.
In the table, the feature vector for position $i$ is the column indexed by $i$. In this case
it records the truth values of the displayed subformulas of $\varphi$ at that position.
\end{example}

\subsection{Transformer encoder}
\label{sec: Transformer}

We model a transformer encoder as a layered sequence model over a finite alphabet $\Sigma$.
Given an input string $w = w_0w_1\cdots w_{n-1}\in\Sigma^+$, an input embedding
function produces an initial sequence of vector valued $\vv_i^{(0)} \in \mathbb{R}^d$ token representations,
\[
\mathcal{H}^{(0)}(w)=(\vv_0^{(0)},\dots,\vv_{n-1}^{(0)}).
\]
A $k$-layer transformer encoder $F$ then iteratively updates this sequence, producing
for each layer $i\in\{1,\dots,k\}$ a sequence of token representations
\[
\mathcal{H}^{(i)}(w)=(\vv_0^{(i)},\dots,\vv_{n-1}^{(i)})
\]

A transformer encoder can be used for string classification using a final classification head that maps $\mathcal{H}^{(k)}(w)$ to a Boolean output.

\subsection{Transformers and linear temporal logic}
Recent work suggests a close connection between transformer expressivity and different variants of LTL.
This work has focused on theoretical abstractions of the transformer models with \emph{hard attention scores}\footnote{Transformers where, for a fixed $i$, given the attention scores $a_{ij}$ for each position $j$, the pooling function $\fpool$ is restricted to only the top-scoring vectors $\vv_j$: in unique hard attention it selects only one winner $\vv_{j}$ with largest $a_{ij}$, while in average-hard attention it averages over all $\vv_{j}$ with corresponding maximum $a_{ij}$ with tied scores. In practice $\fpool$ is usually weighted sum of $\vv_j$, with each $\vv_j$ weighted by $\mathsf{softmax}(a_{ij})$}.
We will briefly revisit some of these results that motivate our methods.
A key result has been that transformers can express LTL.
\begin{theorem}[Informal. \citet{barcelo2024logical}]
\label{thm:barcelo}
    Let $\Sigma$ be a finite alphabet and $\phi$ be an LTL formula, then there exists a hard attention transformer $F$  that positively classifies a sequence $w$ iff $w \models \phi$.
\end{theorem}
\citet{Star_free} have further strengthened \citet{barcelo2024logical}'s results by showing that there are families of hard attention transformers that are equally expressive as LTL.
A key theoretical insight from the proof of \citet{barcelo2024logical} and strengthened by \citet{Star_free} is that each encoder layer of a hard attention transformer can only increase the since/until temporal operator depth by one.

\begin{theorem}[Informal since/until depth hierarchy, \citet{Star_free}]
For the temporal depth measured by nesting of the binary temporal operators $U$ (or Since or both), the languages recognized by $k$-layer hard-attention transformers form a strict hierarchy by $k$. Equivalently, adding one encoder layer increases expressivity by at most one unit of temporal-depth, and this bound is tight.
\end{theorem}

Li et al. \cite{li2025characterizing} and \citet{journals/corr/abs-2412-09925}
have reduced the gap between expressivity of hard attention transformers, soft attention transformers, and LTL.

%% file: Temporal_IDT.tex
\section{Iterated temporal decision trees}
\label{sec:ITDT}
We now introduce the formal structure of our distillation model, the \emph{Iterated Temporal Decision Tree} (ITDT).
ITDTs consist of a sequence of \emph{temporal decision trees} (TDTs), which are decision trees with LTL formulas as decision predicates.
In an ITDT, each subsequent TDT layer allows nesting of an additional temporal modality.
Hence, a $k$-layer ITDT can represent any LTL formula with temporal depth up to $k$. In the following, we formalize the ITDT model, starting with TDTs.

\begin{definition}[Temporal Decision Tree (TDT)]
\label{def:TDT}
Let $\Sigma$ be a finite alphabet and let $\Delta$ be a set of LTL formulas over $\Sigma$.
A temporal decision tree over $\Delta$ is a binary decision tree whose internal nodes are labeled by formulas from $\Delta$ and whose leaves are labeled in $\{0,1\}$.
\end{definition}

A TDT \;$\T$ maps each position $(w,i)$ of a word $w \in \Sigma^{+}$ to a value in $\{0,1\}$.
At each internal node labeled $\varphi$, it follows the true branch if $(w,i)\models\varphi$ and the false branch otherwise. The label of the reached leaf is denoted by $\T[w,i]$.
Since a decision tree can realize any Boolean function over finitely many
Boolean tests, a TDT over $\Delta$ can represent any Boolean combination of LTL formulas in $\Delta$. The next example illustrates this construction.

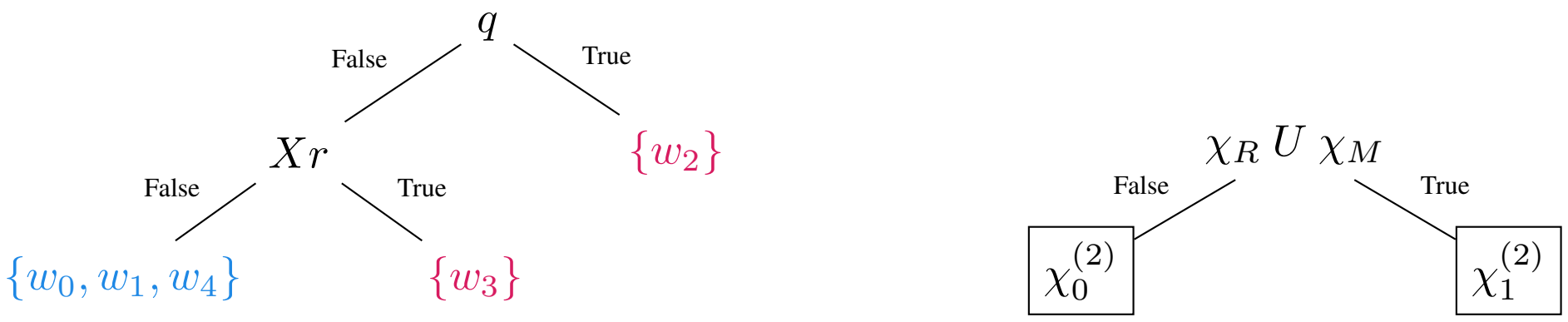
\begin{figure}[t]
\centering
\vspace{-1mm}

\begin{subfigure}[t]{0.56\linewidth}
\centering
\begin{tikzpicture}[
  level 1/.style={sibling distance=30mm, level distance=10mm},
  level 2/.style={sibling distance=28mm}
]
  \node {$q$}
    child {
      node {$Xr$}
        child {node[label={[yshift=-1mm]}]
          {\textcolor{color2}{$\{w_0,w_1,w_4\}$}}
          edge from parent node[above left, draw=none] {\tiny False}}
        child {node[label={[yshift=-1mm]}]
          {\textcolor{color1}{$\{w_3\}$}}
          edge from parent node[above right, draw=none] {\tiny True}}
      edge from parent node[above left,draw=none] {\tiny False}
    }
    child {
      node[label={[yshift=-1mm]}]
      {\textcolor{color1}{$\{w_2\}$}}
      edge from parent node[above right,draw=none] {\tiny True}
    };
\end{tikzpicture}
\caption{Layer 1}
\label{fig:tdt_q_or_xr}
\end{subfigure}
\hfill
\begin{subfigure}[t]{0.38\linewidth}
\centering
\begin{tikzpicture}[
  level 1/.style={sibling distance=34mm, level distance=10mm}
]
  \node {$\chi_R\ U\ \chi_M$}
    child {node [draw] {$\chi^{(2)}_0$}
      edge from parent node[above left, draw=none] {\tiny False}}
    child {node [draw] {$\chi^{(2)}_1$}
      edge from parent node[above right, draw=none] {\tiny True}};
\end{tikzpicture}
\caption{Layer 2}
\label{fig:itdt_layer2_until}
\end{subfigure}

\caption{(Left) We have a  temporal decision tree for $\psi=q\lor Xr$ on
$w=\texttt{\textcolor{color2}{p}\textcolor{color2}{p}\textcolor{color1}{q}\textcolor{color1}{r}\textcolor{color2}{r}}$.
Positive outputs ($\{w_2,w_3\}$) are in \textcolor{color1}{red}, and negative outputs ($\{w_0,w_1,w_4\}$) are in \textcolor{color2}{blue}. Each leaf represents a formula: the left leaf $\chi_L := \neg q\land\neg Xr$, the middle leaf $\chi_M := \neg q\land Xr$, and the right leaf $\chi_R := q$.
(Right) In an ITDT, we can add a second TDT layer $\T_2$ evaluating $\chi_R\ U\ \chi_M$.}
\label{fig:tdt_parallel}
\end{figure}

\begin{example}
\label{example:IDT_ex}
Let $\Delta = \{q, Xr\}$, Figure~\ref{fig:tdt_q_or_xr} shows a TDT for the formula $\psi := q \lor Xr$. Let $w=\texttt{ppqrr}$ be a string, then the TDT
outputs $\T[w,i]=1$ at $i\in\{2,3\}$, and $\T[w,i]=0$ at $i\in\{0,1,4\}$.

\end{example}
The leaves of a TDT naturally represent LTL formulas.
For a leaf $\ell$, let $\mathrm{path}(\ell)$ be the root-to-$\ell$ path, then the leaf formula for leaf $\ell$ is defined as
\[
\chi_\ell := \bigwedge_{u\in \mathrm{path}(\ell)} \mathrm{lit}(u,\ell)
\]
where $\mathrm{lit}(u,\ell)=\phi_u$ if the path to $\ell$ takes the true-branch at node $u$, and $\mathrm{lit}(u,\ell)=\neg\phi_u$ otherwise. \Cref{fig:tdt_q_or_xr} shows leaf formulas for the TDT in \Cref{example:IDT_ex}. We now introduce the notion of \emph{temporal expansions}, which formalizes adding one additional temporal modality to a given set of LTL formulas.

\begin{definition}[Temporal Expansion]
\label{def:temporal_expansion}
Given a set of LTL formulas $\Delta$, let $\Bool(\Delta)$ be its Boolean closure under $\neg,\land,\lor$.
Then the temporal expansion, $t(\Delta)$, of $\Delta$ is defined as:
\[
\begin{aligned}
t(\Delta) \;:=\;& \Bool(\Delta) \cup\ \{\,X\phi \mid \phi \in \Bool(\Delta)\,\} \cup\ \{\,\phi\ U\ \psi \mid \phi,\psi \in \Bool(\Delta)\,\}.
\end{aligned}
\]
\end{definition}

The following example illustrates how temporal expansion provides a new set of deeper LTL formulas.
\begin{example}
Let us define $\Delta=\{p,q\} \cup \{\chi_L,\chi_M,\chi_R\}$, where $\chi_L, \chi_M$ and $\chi_R$ are the  leaf formulas of the TDT from Example~\ref{example:IDT_ex} (see \Cref{fig:tdt_q_or_xr}), where
$\chi_L:=\neg q\land \neg Xr,\quad
\chi_M:=\neg q\land Xr,\quad$
and $\chi_R:=q.$
Then $\Bool(\Delta)$ contains all Boolean combinations of these formulas, for instance $\chi_R\lor \chi_M \equiv q\lor Xr$.
The temporal expansion introduces new formulas such as $p \; U (\chi_R\lor \chi_M ) \equiv p \; U (q \lor Xr)$.
\end{example}
TDTs can represent arbitrary Boolean combinations of a given set of LTL formulas. Temporal expansions can create a new set of features with one deeper temporal depth from a given set of LTL formulas. \emph{Iterated Temporal Decision Trees} allow us to stack multiple layers of TDTs to express arbitrary LTL formulas.  In the following we formally define ITDTs.
\begin{definition}[Iterated Temporal Decision Tree (ITDT)]
\label{def:TIDT}
Fix a base set of LTL formulas $\Delta_1$ over $\Sigma$.
An ITDT with $k$ layers is a sequence of pairs
$\bigl\{(\Delta_i,\T_i)\bigr\}_{i=1}^{k}$
such that:
\begin{itemize}
  \item for every $i=1,\dots,k$, $\T_i$ is a temporal decision tree over $\Delta_i$ and
   \item for every $i=1,\dots,k-1$, we have that
  \[
  \Delta_{i+1} := t \Big(
  \bigcup_{1\leq j\leq i}
  \{\chi^{(j)}_\ell \mid \ell \text{ is a leaf of } \T_j\} \Big),
  \]
  where $\chi^{(j)}_\ell$ is the path formula of leaf $\ell$ in $\T_j$.
\end{itemize}
The output of the ITDT on a word $w$ is $\T_k[w,0]$.
\end{definition}

In the following theorem we show that ITDTs with $k$ layers can express any LTL formula with temporal depth up to $k$.

\begin{restatable}{theorem}{ITDTthm}
\label{thm:itdt_expressivity_depth_k}
Let $\Sigma$ be a finite alphabet and let $\varphi$ be an LTL formula of temporal depth at most $k \geq 1$.
Then there exists an ITDT with $k$ temporal decision tree layers $\{\T_i\}_{i=1}^{k}$, with $\Delta_1=t(\Sigma\cup\{\top\}),$
such that for every word $w\in\Sigma^+$, we have that $
\T_k[w,0]=1 \iff w\models\varphi.$
\end{restatable}

\begin{proof}[Proof sketch]
The proof proceeds by induction on temporal depth. We show that, after layer
\(i\), the accumulated leaf formulas of \(\{\T_j\}_{1\leq j\leq i}\) are rich
enough for a TDT to represent every subformula of \(\varphi\) of temporal depth
at most \(i\).

The base case holds because
\(\Delta_1=t(\Sigma\cup\{\top\})\) contains atoms, their Boolean combinations,
and their one-step temporal extensions. Hence, \(\T_1\) can express the
subformulas of \(\varphi\) of temporal depth at most \(1\).
For the induction step, assume that the accumulated leaf formulas up to $i$-th layer are sufficient to represent all subformulas of \(\varphi\) of temporal
depth at most \(i\). By \Cref{def:TIDT}, the feature set \(\Delta_{i+1}\) is
obtained by applying \(t(\cdot)\) to these accumulated leaf formulas. This
expansion makes available the Boolean combinations of depth-\(i\) subformulas
and their one-step temporal extensions using \(X\) and \(U\). Hence \(\T_{i+1}\)
can express every subformula of \(\varphi\) of temporal depth at most \(i+1\).
Iterating this construction for \(k\) layers yields a TDT \(\T_k\) that can
express \(\varphi\). Therefore, for every \(w\in\Sigma^+\), $\T_k[w,0]=1 \iff w\models\varphi$.
\end{proof}
We provide the full proof of \Cref{thm:itdt_expressivity_depth_k} in the Appendix \ref{sec:appendix_A}. In the following we provide an example of a two-layer ITDT.
\begin{example}[A two-layer ITDT with an Until predicate]\label{ex:itdt_two_layers_until}
Let $w=\texttt{ppqrr}$ and consider the first-layer temporal decision tree $\T_1$
from Example~\ref{example:IDT_ex} for
$\psi := q \lor Xr,$
with decision predicates $\D(\T_1)=\{q,Xr\}$.
Its leaves induce the formulas
$\chi_{L}\equiv(\neg q\wedge \neg Xr),
\chi_{M}\equiv(\neg q\wedge Xr),$ and
$\chi_{R}\equiv q.$
From these we can obtain a formula in the temporal expansion, e.g.
$ q\ U\ (\neg q \wedge Xr),$
and build a second-layer TDT $\T_2$ that evaluates it (Figure~\ref{fig:itdt_layer2_until}).

\end{example}

%% file: Learning.tex
\section{Distilling transformers into iterated temporal decision trees}
\label{sec:Learning}
\usetikzlibrary{calc, backgrounds}

Our distillation algorithm is inspired by proofs for transformer expressivity by \citet{barcelo2024logical}. Their proof shows that hard-attention transformers can express any LTL formula $\varphi$, by encoding the truth value of sub-formulas with temporal depth up to $i$ in the outputs of the $i^{th}$ layer of a transformer.
Furthermore, \citet{Star_free} show that such a construction is tight for temporal depth measured in terms of since/until operators. These observations guide our layer-wise distillation algorithm.

We present a meta-algorithm for distilling ITDTs from a trained transformer model. We later concretize it by describing algorithmic design choices relevant for practical implementation.

Let $\mathcal{W}$ be a training set of input sequences and let $F$ be a trained transformer encoder with $k$ layers.
We want to distill a transformer with $k$ layers into an ITDT with $k$ layers.
Let $\mathcal{H}^{(0)}$ be the Boolean encoding of the input string, with one layer of temporal expansion, i.e., each position in the string has a feature vector containing a Boolean entry for $(w,i) \models \xi$, where $\xi \in t(\Sigma \cup \{\top\})$.
As explained in \Cref{sec: Transformer}, each transformer layer updates these feature vectors.
For each $i\in\{1,\dots,k\}$, let $\mathcal{H}^{(i)}$ denote the token representations of all sequences in $\mathcal{W}$ after the $i^{th}$ transformer layer. Let $\mathbf{\mathcal{H}}_F :=
\big(\mathcal{H}^{(0)},\mathcal{H}^{(1)},\dots,\mathcal{H}^{(k)}\big)$ be the set of all sequence representations.

\newenvironment{ALC@prc}{\begin{ALC@g}}{\end{ALC@g}}
\begin{algorithm}
\caption{Distillation Procedure for ITDTs}
\label{alg:LearnITDT}
\begin{algorithmic}[1]
\PROCEDURE{LearnITDT}{$\mathcal{W}, \mathcal{H}_{F}$}
    \STATE ITDT$\gets \emptyset$
    \STATE $\mathcal{U} \gets \mathcal{H}^{(0)}$
    \FOR{$i=1,\dots,k$}
        \STATE $\T_i\gets \mathsf{LearnTDT}(\mathcal{W}, \mathcal{U}, \mathcal{H}^{(i)})$
        \STATE $\Gamma_i \gets t( \bigcup_{1 \leq j\leq i}\{\chi^{(j)}_\ell \mid \ell \text{ is a leaf of } \T_j\})$
        \FOR{$\xi\in\Gamma_i$}
            \STATE $\mathcal{U}\gets \mathsf{Append}(\mathcal{U}, \mathsf{FeatureVector}(\mathcal{W}, \xi))$
        \ENDFOR
        \STATE ITDT$\gets \mathsf{Append}($ITDT, $\T_i)$
    \ENDFOR
    \STATE \textbf{return} ITDT
\ENDPROCEDURE
\end{algorithmic}
\end{algorithm}

Algorithm~\ref{alg:LearnITDT} proceeds layer-wise. It maintains a feature pool $\mathcal U$ that assigns to each position $(w,j)$ in each training sequence $w\in\mathcal W$ a feature vector of logical predicates. Initially, \(\mathcal U=\mathcal H^{(0)}\) contains the Boolean input encoding with one temporal expansion. At iteration $i$, the subroutine $\mathsf{LearnTDT}(\mathcal W,\mathcal U,\mathcal H^{(i)})$, a decision-tree regressor, learns a TDT $\T_i$ that predicts the layer-$i$ transformer representations $\mathcal H^{(i)}$ from the current features $\mathcal U$. Thus, layer $i$ of $F$ supervises layer $i$ of the ITDT. After learning $\T_i$, we expand the feature pool with the leaves of all the previous trees up to $\T_i$. Concretely, we collect the path-formulas of all the TDTs until layer $i$, compute their temporal expansion  using the function $t(\cdot)$, and append to $\mathcal U$ the feature column $\mathsf{FeatureVector}(\mathcal W,\xi)$ by evaluating each formula $\xi$ in the temporal expansion, at each position of each string. Hence, at iteration \(i{+}1\), the learner has access to temporally expanded concepts from layers 1 through $i$.

\subsection{Practical algorithm design}
\label{subsec:prac_algo_design}
Algorithm~\ref{alg:LearnITDT} captures the theoretical core of our distillation procedure. We now discuss different adaptations to the algorithm that enable implementation and improve performance on real-world data.

\paragraph{Learning TDTs.}The subroutine $\mathsf{LearnTDT}$  learns a TDT with supervision from vector-valued transformer representation.
We therefore treat this step as a multi-output regression problem.
In practice, we instantiate $\mathsf{LearnTDT}$ with a standard decision-tree regressor \citep{CART}: internal nodes split on features from the current logical pool \(\mathcal U\), and
each leaf stores the mean transformer representation of the training tokens that reach it.
The resulting tree's leaf predictions are trained to approximate the transformer layer, while its root-to-leaf paths define the formulas that are temporally expanded in the next iteration.
At test time, only the formulas are relevant for prediction and the mean transformer representations are not used anymore.

\paragraph{Restricted temporal expansion.} Temporal expansion (as given in \Cref{def:temporal_expansion}, used in line 6 in \Cref{alg:LearnITDT}) is highly intractable in the worst case.
For a finite set of formulas \(\Delta\), the Boolean closure
\(\mathsf{Bool}(\Delta)\) can contain $O(2^{2^{|\Delta|}})$ semantically
distinct formulas. Moreover, the temporal operators introduce all
pairs \(\varphi U \psi\) with
\(\varphi,\psi\in\mathsf{Bool}(\Delta)\), adding a quadratic overhead in
\(|\mathsf{Bool}(\Delta)|\).
We therefore use a restricted temporal expansion without Boolean closure. Furthermore, in iteration $i$ we temporally expand only the leaves of $\T_i$, denoted by $L_i$, i.e., $L_i = \{\chi^{(i)}_{\ell}\mid \ell \text{ is a leaf of } \T_i\}$. Hence, in practice line 6 of \Cref{alg:LearnITDT} is implemented as:

\[
\Gamma_i
\leftarrow L_i
\cup \{X\phi \mid \phi\in L_i\}
\cup \{\phi U \psi \mid \phi,\psi\in L_i\} \cup \Bigl(\bigcup_{1\leq j \leq i-1} L_j\Bigr).
\]

This restriction does not eliminate Boolean composition: each subsequent TDT can still realize arbitrary Boolean combinations of the formulas available in its input pool. The approximation only removes the exhaustive enumeration of all Boolean combinations before temporal expansion. Instead, the trees learn a task-dependent set of formulas to expose to later layers.
In the experiments we allow additional temporal operators, $\mathsf{Since}$, $\mathsf{Previous}$, $\mathsf{Globally}$ and $\mathsf{Eventually}$  for temporal expansion, in the same way as $U$ and $X$, respectively. However, in our setting, i.e., over finite strings evaluated at $(w,0)$, this does not change the expressive power, but it can yield shorter formulas.

The following algorithmic additions are only made for experiments on protein sequence datasets.

\paragraph{Count features.} In $\mathsf{FeatureVector}(\mathcal{W}, \xi)$, we also add the number of times a $\xi$ is true in a trace, i.e., $\mathsf{Count(\xi)}$, to each position-wise feature vector of each string.
For instance in \Cref{ex: LTL_Evaluation}, if $\xi = p$, then we add the entry $\mathsf{Count(p)} = 2$ to all the feature vectors of $(w,i)$. This is useful for proteins, where the label may depend not only on whether a local pattern occurs,
but also on how often it occurs.
Moreover, this is also consistent with expressivity results of \citet{barcelo2024logical}, who show that transformers can express LTL extended with counting, LTL(C,+).

\paragraph{Avoiding over-compression.} \citet{skean2025layer} show that in layered models like transformers, the final layers can often be over-compressed and less informative than the intermediate or even initial transformer layers. For last layer TDT regression this is especially challenging as decision trees are not able to create partitions fine enough for effective regression to transformer representations. Hence, in the $k^{th}$ iteration of \Cref{alg:LearnITDT}, we completely skip $\mathsf{LearnTDT(\cdot)}$ and only create an additional set of temporal features so that deeper formulas can still be learned and expressed. Hence, the last layer only augments the feature vector with formulas as follows:
\[
\Gamma_k
\leftarrow \Gamma_{k-1}
\cup \{X\phi \mid \phi\in \Gamma_{k-1}\}
\cup \{\phi U \psi \mid \phi,\psi\in \Gamma_{k-1}\} \cup \Bigl(\bigcup_{1\leq j \leq k-2} L_{j}\Bigr).
\]

Thus, although no tree $\T_k$ is learned in the protein experiments, the
final readout still receives formulas with one additional unit of temporal
depth.

\paragraph{Final classifier.} In the final layer for Boolean classification of the whole string we use a linear threshold with Boolean and $\mathsf{Count}$ features. This linear thresholding is also expressible in LTL(C,+). Let $\mathcal{B}$ be the final set of Boolean LTL features available after
the last temporal expansion. For a word $w$, the final classifier has the form
\[
\hat y(w)
=
\mathbbm{1}\!\left[
\beta_0
+
\sum_{\phi\in\mathcal{B}}
\beta_{\phi}\,\mathbbm{1}[(w,0)\models \phi]
+
\sum_{\xi\in\mathcal{B}}
\alpha_{\xi}\,\mathsf{Count}_{w}(\xi)
>0
\right],
\]

Any rational affine threshold of this form is
expressible in $\mathrm{LTL}(C,+)$ \cite{barcelo2024logical}. We learn such a threshold through ridge regression on $\Gamma_{k}$.

%% file: Experiments.tex
\section{Experiments}
\label{sec:experiments}

We organize the experiments around five research questions (RQs) that test the main claims behind ITDT distillation.
The method is motivated by hard-attention expressivity results~\cite{barcelo2024logical, Star_free}, but practical transformer encoders use soft attention~\cite{vaswani2017attention}.
We therefore first test ITDTs in a synthetic setting where the target concept is known to be LTL-expressible.
\textbf{RQ1.} Can ITDTs recover accurate LTL formulas from soft-attention transformer encoders?
We then ask whether the method extends to real-world protein sequence tasks.
\textbf{RQ2.} Can ITDTs accurately distill transformer encoders on real-world sequence tasks?
Next, we isolate the two main components of the method: layer-wise transformer supervision and temporal feature expansion.
\textbf{RQ3.} How much does layer-wise transformer supervision improve ITDT learning?
\textbf{RQ4.} How much does temporal feature expansion improve ITDT learning?
Finally, we ask whether the learned model is interpretable, not merely accurate.
\textbf{RQ5.} Do ITDTs recover compact and interpretable rules?

\subsection{Experimental setup}

We evaluate ITDTs on an established LTL benchmark and four protein sequence datasets.
For the protein tasks, we fine-tune the protein language model ESM-2-T6 (8M parameters) \cite{lin_evolutionary-scale_2023}. To run the experiments we used a single H100  80G GPU.
We describe both experimental settings below.

\textbf{LTL benchmarks.}
Learning LTL specifications from traces is a standard benchmark problem in
formal methods.
We use an established synthetic benchmark for LTL learning \cite{10.1145/298595.298598,DBLP:conf/fmcad/NeiderG18,TACAS_Benchmark}.
The benchmark contains nine formulas covering three common classes of sequence
properties: existence, absence, and universality. We give the formulas and trace
encoding in Appendix~\ref{sec:appendix}. For each formula, we train a transformer
with 10$^{5}$ parameters from scratch using 700 training traces, 100
validation traces, and 200 test traces. Trace lengths range from 10 to 100, and
traces are generated with the sampling suite of \citet{TACAS_Benchmark}. We distill ITDTs in this case without any counting features or linear thresholds. This keeps ITDT expressivity strictly within LTL.

\textbf{Protein sequence benchmarks.}
Protein sequences are naturally represented as strings over the amino-acid
alphabet. This makes them a suitable testbed for ITDTs, as temporal formulas can express sequence-level patterns such as the presence, absence, order, or repeated
occurrence of amino-acid motifs. We also use the counting features and skip distillation of the last layer\footnote{We do identical skipping of supervision over last layer in all the ITDTs for ESM-2 ablations as well.} as explained in \Cref{subsec:prac_algo_design}.
Specifically, we focus on binary peptide classification tasks and protein language models to
test whether ITDTs can be used in practical applications.
We have selected four distinct datasets for our research:

\textit{CPP924.} A widely adopted dataset for cell-penetrating peptide prediction \cite{wei_skipcpp-pred:_2017, ccp_adopters:_2023, cpp_adopters:_2024} containing 924 peptides sequences labeled as cell-penetrating or non cell-penetrating.

\textit{ToxinPred 3.0} \cite{rathore_toxinpred_2024}. A peptide toxicity prediction dataset. Peptides sequences are labeled as either toxic or non-toxic. The training set contains 8828 samples while the independent test set contains 2208 samples.  The dataset is an updated version of the ToxinPred benchmark \cite{toxinpred2:_2022}.

\textit{ACP740} \cite{yi_acp-dl:_2019, acp_adopters:_2021, acp_adopters:_2025}. A dataset for anticancer peptide (ACP) prediction, comprising 740 peptide sequences labeled as anticancer or non-anticancer.

\textit{AMP Scanner V2}  \cite{veltri_deep_2018, amp_adopters:_2022}. A dataset for antimicrobial peptide (AMP) prediction, comprising 1732 samples in the train-val dataset and 1024 samples in the independent test set.

CPP924, Toxinpred 3.0 and AMP Scanner V2 come with an independent test set, therefore we use the training set for finetuning and distillation and the test set for evaluation, running a total of 5 seeds per dataset. Performance on ACP740 is instead evaluated through a 5 fold cross validation procedure.

\newcommand{\nentry}[2]{$#1 {\scriptstyle \pm #2}$}

\newcommand{\bentry}[2]{$\mathbf{#1} {\scriptstyle \pm #2}$}

\begin{table}[h]
\centering
\footnotesize
\caption{Accuracy (mean $\pm$ std) on four protein classification datasets.
ESM-2-T6 is the fine-tuned teacher model. ITDT is distilled with layer-wise
ESM-2 supervision (RQ2). ITDT-Random substitutes transformer representations
with random Gaussian vectors (RQ3). ITDT-GT Guidance replaces them with the
ground-truth label broadcast to all sequence positions (RQ3). ITDT-No Expansion
removes temporal expansion, retaining only aggregation features (RQ4).}
\label{tab:multiseed_results1}
\scalebox{1.2}{
\begin{tabular}{lcccc}
\toprule
\textbf{Method} & \textbf{CPP924} & \textbf{ToxinPred3.0} & \textbf{ACP740} & \textbf{AMP Scanner V2} \\
\midrule
ESM2              & \nentry{0.92}{0.01} & \nentry{0.88}{0.01} & \nentry{0.86}{0.05} & \nentry{0.92}{0.00} \\
\midrule
ITDT             & \bentry{0.92}{0.02} & \bentry{0.85}{0.00} & \bentry{0.84}{0.03} & \bentry{0.87}{0.01} \\
ITDT-Random       & \nentry{0.90}{0.00} & \nentry{0.83}{0.00} & \nentry{0.79}{0.03} & \nentry{0.86}{0.00} \\
ITDT-GT Guidance  & \nentry{0.87}{0.02} & \bentry{0.85}{0.00} & \nentry{0.78}{0.05} & \nentry{0.85}{0.00} \\
{ITDT-No Expansion}       & \nentry{0.88}{0.01} & \nentry{0.81}{0.00} & \nentry{0.80}{0.02} & \nentry{0.81}{0.01} \\

\bottomrule
\end{tabular}
}
\end{table}

\paragraph{RQ1. ITDTs can recover accurate LTL formulas from soft attention transformers.}

 ITDTs match transformer accuracy on all nine LTL formulas, with near-perfect ground-truth prediction accuracy throughout (Appendix~\ref{sec:appendix}, Table~\ref{tab:ltlf_results}). The learned formulas have temporal depth at most $1$ and tree depth between $2$ and $4$.
 Hence, the formulas are both accurate and succinct. Hyperparameters used for the model are in Appendix \ref{subsec_hps}.

\paragraph{RQ2. ITDTs accurately distill transformer encoders on real-world sequence tasks.}Table~\ref{tab:multiseed_results1} shows that \textbf{ITDT} closely tracks ESM-2 performance across all four datasets, with a maximum gap of 5\% on AMP Scanner V2. On CPP924 and ACP740 the difference falls within one standard deviation of ESM2, indicating that the distilled temporal formulas capture most of the predictive signal learned by the teacher. We report additional metrics and fidelity against teacher prediction in Appendix \ref{app:experimental}. Hyperparameters used for the models are in Appendix \ref{subsec_hps}.

\paragraph{RQ3. Transformer guidance helps in learning ITDTs.}
    To isolate the role of transformer supervision, we use two ablations with alternative supervision signals.
In \emph{ITDT-Random}, we replace transformer hidden states with random Gaussian vectors.
In \emph{ITDT-GT Guidance}, we replace hidden states with the ground-truth label broadcast to all positions.
Both are strong baselines: GT Guidance receives label information at every ITDT layer, while \emph{ITDT-Random} resembles \emph{extremely randomized trees} by generating many independent random features, from which ridge regression selects features useful for classification~\cite{Extremely_randomized_trees}.

    On LTL benchmarks (Appendix~\ref{sec:appendix} in \Cref{tab:ltlf_results}) we observe that both ITDT trained on transformer guidance and ITDT-GT guidance achieve near perfect accuracy, while ITDT trained on random guidance performs well on seven out of nine formulas, but fail catastrophically on two formulas. We make two key inferences from these observations: first, that transformer guidance is at least as good as uniform ground-truth guidance at each ITDT layer, and second, that intermediate transformer guidance is clearly better than random guidance.

    On protein benchmarks (see \Cref{tab:multiseed_results1}), ITDTs generally outperform, and otherwise match, the ablations. This confirms that ESM-2-T6 transformer representations provide better supervision than random noise or ground-truth labels alone.

\paragraph{RQ4. Temporal features are necessary for accurate distillation.}
To determine whether temporal expansion drives distillation quality or whether transformer
guidance alone is sufficient, we ablate ITDT-No Expansion, which removes temporal
expansion and restricts each layer to boolean and count features of the sequence alphabet. We observe in table \ref{tab:multiseed_results1} that performance drops
consistently across all four datasets, confirming that the LTL hypothesis space is a
necessary component of accurate distillation and not merely a redundant enrichment of
the feature pool.

\begin{figure}[H]
    \centering
    \includegraphics[width=0.6\linewidth]{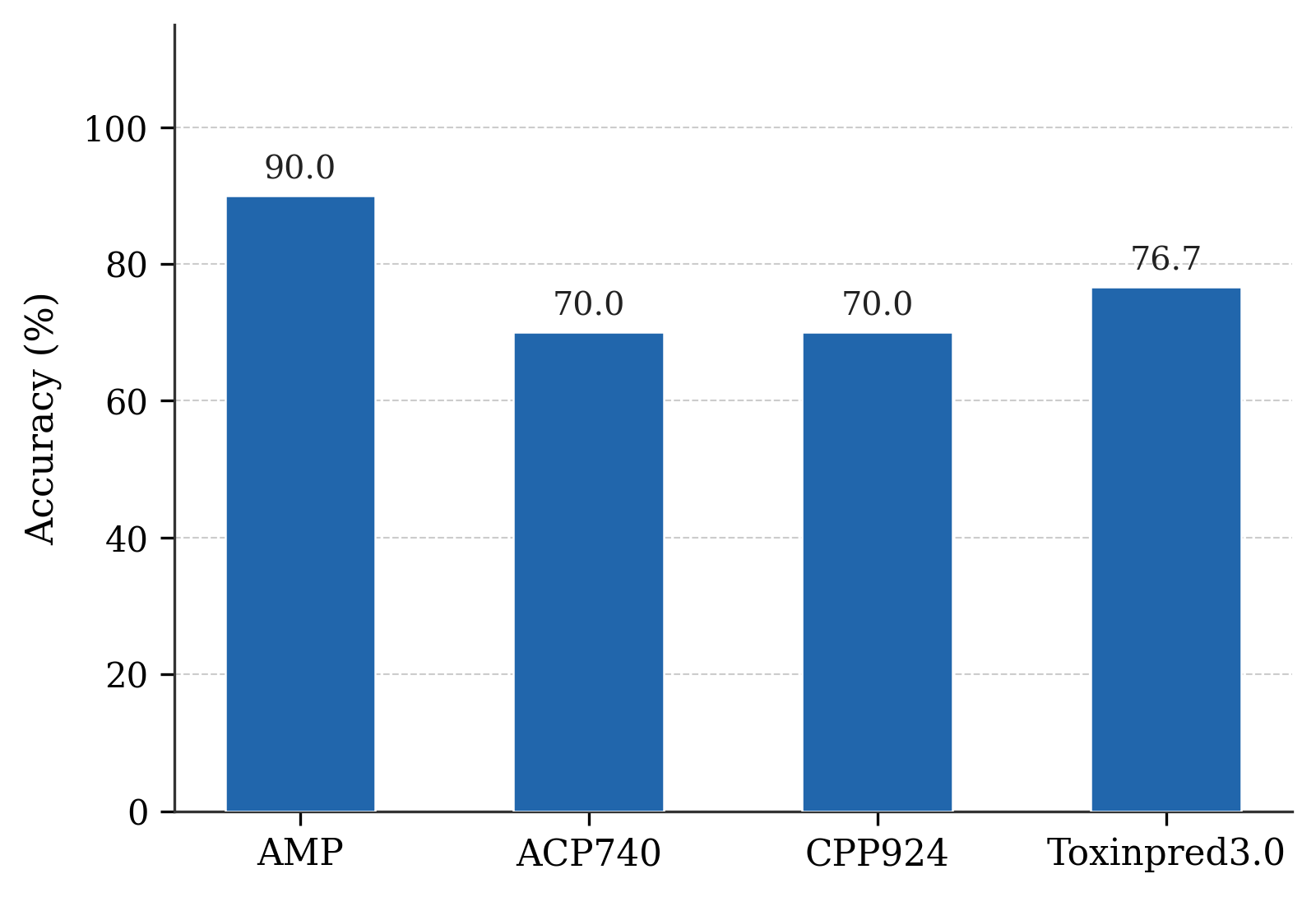}
    \caption{Average accuracy of LLM-as-expert on predicting the correct label for distilled rules.}
    \label{fig:llm_summary}
\end{figure}

\paragraph{RQ5. ITDTs can recover biologically relevant discriminative patterns.} \label{par_RQ5} To test whether final-layer ITDT rules are interpretable beyond their predictive accuracy, we use an LLM-as-expert pipeline inspired by auto-interpretability~\cite{bricken2023monosemanticity, DBLP:conf/icml/PauloMJB25}.
We use Lasso instead of Ridge to obtain sparser rules, at the cost of some accuracy degradation (5\% in the worst case) on ToxinPred 3.0 and AMP Scanner V2.
For each dataset we take 3 runs at random, we then select the five largest positive- and negative-coefficient rules, corresponding to the positive and negative classes, and rank them by absolute coefficient value.\footnote{Lasso sparsity makes coefficient magnitude a useful proxy for rule predictiveness, while reducing the spread of weight across correlated rules.}
We then ask an LLM-as-expert (GPT-5.5)~\cite{openai2026gpt55} to identify the class suggested by each rule, given only the task description, the rule, and the operator semantics. Figure~\ref{fig:llm_summary} reports average accuracy across seeds.
The evaluator performs above chance on all four tasks: 90.0\% on AMP Scanner V2, 76.7\% on ToxinPred 3.0, and 70.0\% on both ACP740 and CPP924.
Thus, ITDT rules appear to capture sequence-level patterns that are broadly consistent with biochemical priors, rather than only predictive artifacts.
We provide per-seed results, the LLM prompt, examples of learned rules and quantitative results for Lasso regression in Appendix~\ref{app:experimental}.

\newcommand{\ltlcomparisonTable}{%
\begingroup
\small
\setlength{\tabcolsep}{3.5pt}
\renewcommand{\arraystretch}{1.0}
\begin{adjustbox}{max width=\textwidth, center}
\begin{tabular}{c|cc|cc|cc}
\multicolumn{1}{c|}{} & \multicolumn{2}{c|}{Transformer} & \multicolumn{2}{c|}{ITDT} & \multicolumn{2}{c}{ITDT--No Distillation}\\
$\phi$ & Acc. & F1 & Acc. & F1 & Acc. & F1\\
\hline
$\phi_1$ & $1.000\pm0.000$ & $1.000\pm0.000$ & $1.000\pm0.000$ & $1.000\pm0.000$ & $1.000\pm0.000$ & $1.000\pm0.000$ \\
$\phi_2$ & $1.000\pm0.000$ & $1.000\pm0.000$ & $1.000\pm0.000$ & $1.000\pm0.000$ & $1.000\pm0.000$ & $1.000\pm0.000$ \\
$\phi_3$ & $1.000\pm0.000$ & $1.000\pm0.000$ & $1.000\pm0.000$ & $1.000\pm0.000$ & $1.000\pm0.000$ & $1.000\pm0.000$ \\
$\phi_4$ & $0.996\pm0.002$ & $0.996\pm0.002$ & $0.957\pm0.068$ & $0.957\pm0.069$ & $0.556\pm0.020$ & $0.535\pm0.033$ \\
$\phi_5$ & $0.996\pm0.007$ & $0.996\pm0.007$ & $0.964\pm0.063$ & $0.963\pm0.065$ & $0.999\pm0.001$ & $0.999\pm0.001$ \\
$\phi_6$ & $0.995\pm0.001$ & $0.995\pm0.001$ & $0.982\pm0.030$ & $0.982\pm0.030$ & $0.533\pm0.015$ & $0.506\pm0.030$ \\
$\phi_7$ & $0.998\pm0.001$ & $0.998\pm0.001$ & $0.993\pm0.004$ & $0.993\pm0.004$ & $0.980\pm0.001$ & $0.980\pm0.001$ \\
$\phi_8$ & $1.000\pm0.000$ & $1.000\pm0.000$ & $1.000\pm0.000$ & $1.000\pm0.000$ & $1.000\pm0.000$ & $1.000\pm0.000$ \\
$\phi_9$ & $1.000\pm0.000$ & $1.000\pm0.000$ & $1.000\pm0.001$ & $1.000\pm0.001$ & $1.000\pm0.000$ & $1.000\pm0.000$ \\
\end{tabular}
\end{adjustbox}
\endgroup
}

\section{Conclusion and limitations}
We presented a method for distilling transformer encoders into accurate and interpretable symbolic models.
The key idea is Iterated Temporal Decision Tree (ITDT): a layer-wise sequence of temporal decision trees whose decision splits are linear temporal logic (LTL) formulas.
ITDTs can express any LTL formula and our distillation algorithm learns them from transformer hidden representations in a layer-by-layer fashion.
Each ITDT layer introduces features with one additional temporal operator, mirroring the expressivity view that each transformer layer can add temporal depth. Empirically, ITDTs achieve near perfect accuracy on LTL learning benchmarks and distill interpretable rules for protein sequence tasks, often with minimal loss in accuracy.
Our LLM-as-expert analysis further suggests that the learned formulas are aligned with broad biochemical priors.

\paragraph{Limitations.}
Even with practical adaptations (\Cref{sec:Learning}), the ITDT features grow quadratically with formulas being expanded. This makes large-vocabulary domains, e.g., natural language, challenging for the current implementation.
However, once the feature set is fixed, LTL evaluation can be made linear in sequence length~\cite{rosu2001synthesizing}, whereas transformer self-attention is quadratic~\cite{vaswani2017attention}.

%% file: Appendix.tex
\section{Appendix to theoretical results}
\label{sec:appendix_A}

\ITDTthm*

\begin{proof}
Fix an LTL formula \(\varphi\) with temporal depth at most \(k\). We construct the
ITDT layer by layer.

For a finite set of formulas \(\Gamma\), let \(\mathrm{FullTree}(\Gamma)\) denote
the complete decision tree that contains every formula in \(\Gamma\) on each
root-to-leaf path. Hence, its leaves encode all truth assignments to \(\Gamma\).
Therefore every Boolean combination of formulas in \(\Gamma\) is equivalent to a
Boolean combination of the tree's leaf path formulas.

We prove by induction that, after constructing layer \(i\), every subformula of
\(\varphi\) with temporal depth at most \(i\) is equivalent to a Boolean
combination of the leaf path formulas produced up to layer \(i\).

For \(i=1\), set \(\Delta_1=t(\Sigma\cup\{\top\})\). Every subformula of
\(\varphi\) with temporal depth at most \(1\) is a Boolean combination of formulas
in \(\Delta_1\): depth-\(0\) formulas are Boolean combinations of atoms, and
depth-\(1\) temporal formulas have the form \(X\alpha\) or \(\alpha U \beta\) with
\(\alpha,\beta\in\Bool(\Sigma\cup\{\top\})\). Let \(P_1\subseteq \Delta_1\) be the
finite set of predicates needed for these subformulas, and set
\[
\T_1:=\mathrm{FullTree}(P_1).
\]
Then all subformulas of depth at most \(1\) are Boolean combinations of the leaf
path formulas of \(\T_1\).

Now suppose layers \(1,\ldots,i\) have been constructed, and let \(\Gamma_i\) be
the set of all leaf path formulas produced so far. By the induction hypothesis,
every subformula of \(\varphi\) of depth at most \(i\) is equivalent to a Boolean
combination of formulas in \(\Gamma_i\). Since
\[
\Delta_{i+1}=t(\Gamma_i),
\]
the set \(\Delta_{i+1}\) contains \(\Bool(\Gamma_i)\) and all formulas
\[
X\alpha
\qquad\text{and}\qquad
\alpha U \beta
\]
with \(\alpha,\beta\in\Bool(\Gamma_i)\). Hence every subformula of \(\varphi\) of
depth at most \(i+1\) is a Boolean combination of formulas in \(\Delta_{i+1}\).
Let \(P_{i+1}\subseteq\Delta_{i+1}\) be the finite set of predicates needed for
these subformulas, and set
\[
\T_{i+1}:=\mathrm{FullTree}(P_{i+1}).
\]
Then the leaf path formulas of \(\T_{i+1}\) make all subformulas of depth at most
\(i+1\) recoverable as Boolean combinations.

After \(k\) layers, \(\varphi\) itself is a Boolean combination of the predicates
queried by \(\T_k\). We label each leaf of \(\T_k\) by \(1\) exactly when the
corresponding truth assignment satisfies \(\varphi\) , and by \(0\)
otherwise. Therefore, for every word \(w\in\Sigma^+\),
\[
\T_k[w,0]=1
\quad\Longleftrightarrow\quad
w\models\varphi .
\]
\end{proof}

\section{Appendix to experiments}
\label{sec:appendix}
\label{app:experimental}
\subsection{LTL benchmarks experiments and results}
Each trace is encoded as a token string over a state alphabet. For formulas over two atomic propositions, the four possible valuations are mapped to the symbols $\{\text{A, B, C, D}\}$, corresponding to $\neg p_0 \wedge \neg p_1$, $\neg p_0 \wedge p_1$, $p_0 \wedge \neg p_1$, and $p_0 \wedge p_1$, respectively. For formulas over three propositions, four additional symbols $\{\text{E, F, G, H}\}$ are introduced analogously. Trace lengths range from 10 to 100 tokens.

\begin{table}[htbp]
\centering
\caption{Common LTL patterns used in practice~\protect\cite{10.1145/298595.298598, DBLP:conf/fmcad/NeiderG18}. $G$ is globally operator, $F$ is eventually and $U$ is until}
\label{tab:common_ltl_patterns}
\begin{tabular}{ccc}
\toprule
Absence & Existence & Universality \\
\midrule
$\varphi_{a1}: \G(\neg p_0)$
&
$\varphi_{e1}: \F(p_0)$
&
$\varphi_{u1}: \G(p_0)$
\\[0.4em]

$\varphi_{a2}: \F(p_1) \rightarrow (\neg p_0 \U p_1)$
&
$\varphi_{e2}: \G(\neg p_0 \vee \F(p_0 \wedge \F(p_1)))$
&
$\varphi_{u2}: \F(p_1) \rightarrow (p_0 \U p_1)$
\\[0.4em]

$\varphi_{a3}: \G(p_1 \rightarrow \G(\neg p_0))$
&
$\varphi_{e3}: \G(p_0 \wedge (\neg p_1 \rightarrow (\neg p_1 \U (p_2 \wedge \neg p_1))))$
&
$\varphi_{u3}: \G(p_1 \rightarrow \G(p_0))$
\\
\bottomrule
\end{tabular}
\end{table}

\newcommand{\datasetcomparisontablefull}{%
\begingroup
\small
\setlength{\tabcolsep}{3.5pt}
\renewcommand{\arraystretch}{1.0}
\begin{adjustbox}{max width=\textwidth, center}
\begin{tabular}{c|cc|cc|cc|cc}
\multicolumn{1}{c|}{} & \multicolumn{2}{c|}{ESM2} & \multicolumn{2}{c|}{ITDT--reg} & \multicolumn{2}{c|}{ITDT--ESM2} & \multicolumn{2}{c}{ITDT--tree}\\
Dataset & Acc. & F1 & Acc. & F1 & Acc. & F1 & Acc. & F1\\
\hline
ToxinPred & $0.877\pm0.007$ & $0.877\pm0.007$ & $0.857\pm0.004$ & $0.857\pm0.004$ & $0.853\pm0.004$ & $0.853\pm0.004$ & $0.800\pm0.019$ & $0.799\pm0.019$ \\
Hemopi2   & $0.799\pm0.010$ & $0.798\pm0.009$ & $0.750\pm0.006$ & $0.747\pm0.006$ & $0.757\pm0.011$ & $0.754\pm0.011$ & $0.655\pm0.031$ & $0.648\pm0.033$ \\
ACP740    & $0.865\pm0.014$ & $0.865\pm0.014$ & $0.838\pm0.017$ & $0.837\pm0.017$ & $0.818\pm0.006$ & $0.817\pm0.006$ & $0.806\pm0.014$ & $0.806\pm0.014$ \\
CPP924    & $0.922\pm0.019$ & $0.921\pm0.019$ & $0.905\pm0.014$ & $0.905\pm0.014$ & $0.896\pm0.016$ & $0.896\pm0.015$ & $0.841\pm0.018$ & $0.841\pm0.018$ \\
\end{tabular}
\end{adjustbox}
\endgroup
}

\begin{table}[htbp]
\centering
\caption{Ground-truth prediction accuracy on the LTL learning benchmark across ablations.
Results are averaged over three random seeds, error bars report standard deviation across seeds.
Bold marks the best non-transformer method for each formula.}
\label{tab:ltlf_results}
\small
\setlength{\tabcolsep}{4.5pt}
\resizebox{\linewidth}{!}{
\begin{tabular}{l|c|cccc}
\toprule
Formula
& Transformer
& ITDT
& ITDT- GT Guidance
& ITDT- Random
& ITDT- No Expansion \\
\midrule
\multicolumn{6}{l}{\textit{Absence}} \\
$\varphi_{a1}$ & \nentry{0.999}{0.002} & \bentry{0.997}{0.003} & \bentry{0.997}{0.003} & \nentry{0.995}{0.009} & \bentry{0.997}{0.003} \\
$\varphi_{a2}$ & \nentry{0.995}{0.005} & \nentry{0.997}{0.006} & \bentry{1.000}{0.000} & \nentry{0.697}{0.103} & \nentry{0.500}{0.010} \\
$\varphi_{a3}$ & \nentry{1.000}{0.001} & \nentry{0.998}{0.003} & \bentry{1.000}{0.000} & \nentry{0.967}{0.036} & \nentry{0.998}{0.003} \\
\midrule
\multicolumn{6}{l}{\textit{Existence}} \\
$\varphi_{e1}$ & \nentry{1.000}{0.001} & \nentry{0.998}{0.003} & \nentry{0.998}{0.003} & \nentry{0.987}{0.013} & \bentry{1.000}{0.000} \\
$\varphi_{e2}$ & \nentry{0.996}{0.002} & \bentry{1.000}{0.000} & \nentry{0.997}{0.003} & \nentry{0.987}{0.003} & \bentry{1.000}{0.000} \\
$\varphi_{e3}$ & \nentry{0.998}{0.003} & \bentry{0.995}{0.005} & \bentry{0.995}{0.005} & \nentry{0.988}{0.008} & \nentry{0.993}{0.003} \\
\midrule
\multicolumn{6}{l}{\textit{Universality}} \\
$\varphi_{u1}$ & \nentry{1.000}{0.000} & \bentry{1.000}{0.000} & \bentry{1.000}{0.000} & \bentry{1.000}{0.000} & \bentry{1.000}{0.000} \\
$\varphi_{u2}$ & \nentry{0.995}{0.004} & \nentry{0.997}{0.003} & \bentry{1.000}{0.000} & \nentry{0.538}{0.032} & \nentry{0.502}{0.006} \\
$\varphi_{u3}$ & \nentry{0.999}{0.003} & \nentry{0.997}{0.006} & \nentry{0.997}{0.006} & \nentry{0.990}{0.010} & \bentry{1.000}{0.000} \\
\bottomrule
\end{tabular}
}
\end{table}

\subsection{Quantitative results with Lasso regression}
\label{sub_lasso}

We show here the results with substituting Ridge regression in ITDT with Lasso regression to promote sparsity and select the rules for the llm-as-expert pipeline. While we experiment with three different settings of regularization weight ${\alpha}$, for the LLM-as-expert pipeline we select the rules learned with ${\alpha}$=0.005 as it consistently provides a low number of features with the smallest degradation of performance across datasets and seeds. Lasso is less accurate than Ridge on two datasets (ToxinPred 3.0 and AMP Scanner V2), yet it retains at least 90\% of the accuracy of the teacher on every dataset. This gap reflects a deliberate trade-off: whereas the Ridge readout is optimized for predictive accuracy, the Lasso readout keeps only a small subset of rules, making the most predictive ones easier to isolate and inspect.

\begin{table}[H]
\centering
\caption{Results of ITDT with Lasso regression across protein datasets and regularization strengths $\alpha$. Values are mean $\pm$ std over seeds. Non-zero: mean number of rules with non-zero coefficients. }
\label{tab:lasso_results}
\resizebox{\textwidth}{!}{%
\begin{tabular}{llccccc}
\toprule
\textbf{Dataset} & \textbf{$\alpha$} & \textbf{Accuracy} & \textbf{F1 macro} & \textbf{MCC} & \textbf{ROC-AUC} & \textbf{Non-zero} \\
\midrule
\multirow{4}{*}{TOXINPRED}
 & 0.005 & $0.81 \pm 0.00$ & $0.81 \pm 0.00$ & $0.63 \pm 0.01$ & $0.89 \pm 0.00$ & $71 \pm 6$ \\
 & 0.01  & $0.80 \pm 0.01$ & $0.80 \pm 0.01$ & $0.61 \pm 0.01$ & $0.89 \pm 0.00$ & $39 \pm 8$ \\
 & 0.05  & $0.78 \pm 0.01$ & $0.78 \pm 0.01$ & $0.60 \pm 0.01$ & $0.84 \pm 0.02$ & $8 \pm 2$ \\
\midrule
\multirow{4}{*}{CPP924}
 & 0.005 & $0.93 \pm 0.00$ & $0.93 \pm 0.00$ & $0.87 \pm 0.00$ & $0.98 \pm 0.00$ & $97 \pm 3$ \\
 & 0.01  & $0.93 \pm 0.01$ & $0.93 \pm 0.01$ & $0.85 \pm 0.02$ & $0.97 \pm 0.00$ & $58 \pm 3$ \\
 & 0.05  & $0.85 \pm 0.01$ & $0.84 \pm 0.01$ & $0.69 \pm 0.02$ & $0.93 \pm 0.01$ & $18 \pm 5$ \\
\midrule
\multirow{4}{*}{ACP740}
 & 0.005 & $0.84 \pm 0.03$ & $0.84 \pm 0.03$ & $0.68 \pm 0.07$ & $0.91 \pm 0.03$ & $102 \pm 4$ \\
 & 0.01  & $0.83 \pm 0.04$ & $0.83 \pm 0.04$ & $0.66 \pm 0.07$ & $0.90 \pm 0.03$ & $50 \pm 7$ \\
 & 0.05  & $0.76 \pm 0.03$ & $0.76 \pm 0.03$ & $0.53 \pm 0.06$ & $0.84 \pm 0.03$ & $11 \pm 4$ \\
\midrule
\multirow{4}{*}{AMP SCANNER V2}
 & 0.005 & $0.84 \pm 0.00$ & $0.84 \pm 0.00$ & $0.69 \pm 0.00$ & $0.93 \pm 0.00$ & $120 \pm 7$ \\
 & 0.01  & $0.82 \pm 0.01$ & $0.82 \pm 0.01$ & $0.65 \pm 0.01$ & $0.91 \pm 0.00$ & $60 \pm 2$ \\
 & 0.05  & $0.71 \pm 0.02$ & $0.70 \pm 0.03$ & $0.46 \pm 0.02$ & $0.80 \pm 0.01$ & $7 \pm 2$ \\
\bottomrule
\end{tabular}%
}
\end{table}

\subsection{Additional Metrics for ITDT}
We report here additional useful metrics for ITDT algorithm on protein tasks. We show the results for three models:
\begin{itemize}
    \item \textbf{ESM2} Pretrained Transformer model finetuned on each dataset and utilized as teacher.
    \item \textbf{ITDT-GT} Standard ITDT algorithm, the last classification layer is learned with supervision by ground truth labels of the training set and evaluated both against test set ground truth labels (vs GT) and against ESM2 predictions on the test set (vs Teach).
    \item \textbf{ITDT-Teach} The last classification layer is learned with supervision by ESM2 predictions on the training set and evaluated both against test set ground truth labels (vs GT) and against ESM2 predictions on the test set (vs Teach).
\end{itemize}
\begin{table}[H]
\centering
\caption{CPP924 additional metrics}
\label{tab:cpp924_additional}
\scalebox{1.0}{
\begin{tabular}{llcccc}
\toprule
\textbf{Method} & & \textbf{Accuracy} & \textbf{F1 Macro} & \textbf{ROC-AUC} & \textbf{MCC} \\
\midrule
ESM2 & & \nentry{0.92}{0.01} & \nentry{0.92}{0.02} & \nentry{0.98}{0.00} & \nentry{0.84}{0.03} \\
\midrule
\multirow{2}{*}{ITDT}
  & GT vs GT    & \nentry{0.92}{0.02} & \nentry{0.92}{0.01} & \nentry{0.97}{0.00} & \nentry{0.84}{0.02} \\
  & GT vs Teach & \nentry{0.93}{0.01} & \nentry{0.93}{0.01} & \nentry{0.97}{0.00} & \nentry{0.86}{0.03} \\
\midrule
\multirow{2}{*}{ITDT-Teach}
  & Teach vs GT    & \nentry{0.92}{0.01} & \nentry{0.92}{0.01} & \nentry{0.97}{0.01} & \nentry{0.84}{0.01} \\
  & Teach vs Teach & \nentry{0.93}{0.01} & \nentry{0.93}{0.01} & \nentry{0.98}{0.00} & \nentry{0.87}{0.02} \\
\bottomrule
\end{tabular}
}
\end{table}

\begin{table}[H]
\centering
\caption{ToxinPred3.0 additional metrics}
\label{tab:toxinpred_additional}
\scalebox{1.0}{
\begin{tabular}{llcccc}
\toprule
\textbf{Method} & & \textbf{Accuracy} & \textbf{F1 Macro} & \textbf{ROC-AUC} & \textbf{MCC} \\
\midrule
ESM2 & & \nentry{0.88}{0.01} & \nentry{0.88}{0.01} & \nentry{0.94}{0.00} & \nentry{0.75}{0.01} \\
\midrule
\multirow{2}{*}{ITDT}
  & GT vs GT    & \nentry{0.85}{0.00} & \nentry{0.85}{0.00} & \nentry{0.92}{0.00} & \nentry{0.70}{0.00} \\
  & GT vs Teach & \nentry{0.89}{0.00} & \nentry{0.89}{0.00} & \nentry{0.96}{0.01} & \nentry{0.77}{0.01} \\
\midrule
\multirow{2}{*}{ITDT-Teach}
  & Teach vs GT    & \nentry{0.85}{0.01} & \nentry{0.85}{0.01} & \nentry{0.91}{0.00} & \nentry{0.70}{0.02} \\
  & Teach vs Teach & \nentry{0.91}{0.01} & \nentry{0.91}{0.01} & \nentry{0.97}{0.01} & \nentry{0.82}{0.02} \\
\bottomrule
\end{tabular}
}
\end{table}

\begin{table}[H]
\centering
\caption{ACP740 additional metrics}
\label{tab:acp740_additional}
\scalebox{1.0}{
\begin{tabular}{llcccc}
\toprule
\textbf{Method} & & \textbf{Accuracy} & \textbf{F1 Macro} & \textbf{ROC-AUC} & \textbf{MCC} \\
\midrule
ESM2 & & \nentry{0.86}{0.05} & \nentry{0.86}{0.05} & \nentry{0.91}{0.05} & \nentry{0.73}{0.10} \\
\midrule
\multirow{2}{*}{ITDT}
  & GT vs GT    & \nentry{0.84}{0.03} & \nentry{0.84}{0.02} & \nentry{0.91}{0.03} & \nentry{0.69}{0.05} \\
  & GT vs Teach & \nentry{0.86}{0.03} & \nentry{0.86}{0.03} & \nentry{0.94}{0.01} & \nentry{0.72}{0.05} \\
\midrule
\multirow{2}{*}{ITDT-Teach}
  & Teach vs GT    & \nentry{0.84}{0.03} & \nentry{0.84}{0.03} & \nentry{0.91}{0.04} & \nentry{0.68}{0.07} \\
  & Teach vs Teach & \nentry{0.86}{0.03} & \nentry{0.86}{0.03} & \nentry{0.94}{0.01} & \nentry{0.72}{0.05} \\
\bottomrule
\end{tabular}
}
\end{table}

\begin{table}[H]
\centering
\caption{AMP Scanner V2 additional metrics}
\label{tab:amp_additional}
\scalebox{1.0}{
\begin{tabular}{llcccc}
\toprule
\textbf{Method} & & \textbf{Accuracy} & \textbf{F1 Macro} & \textbf{ROC-AUC} & \textbf{MCC} \\
\midrule
ESM2 & & \nentry{0.92}{0.00} & \nentry{0.92}{0.00} & \nentry{0.97}{0.00} & \nentry{0.85}{0.01} \\
\midrule
\multirow{2}{*}{ITDT}
  & GT vs GT    & \nentry{0.87}{0.01} & \nentry{0.87}{0.01} & \nentry{0.94}{0.00} & \nentry{0.74}{0.02} \\
  & GT vs Teach & \nentry{0.88}{0.01} & \nentry{0.88}{0.01} & \nentry{0.95}{0.00} & \nentry{0.76}{0.02} \\
\midrule
\multirow{2}{*}{ITDT-Teach}
  & Teach vs GT    & \nentry{0.87}{0.01} & \nentry{0.87}{0.01} & \nentry{0.94}{0.00} & \nentry{0.75}{0.01} \\
  & Teach vs Teach & \nentry{0.88}{0.00} & \nentry{0.88}{0.00} & \nentry{0.95}{0.00} & \nentry{0.77}{0.01} \\
\bottomrule
\end{tabular}
}
\end{table}

\subsection{Complexity analysis of ITDT learned rules}

\begin{figure}[H]
    \centering
    \includegraphics[width=1\linewidth]{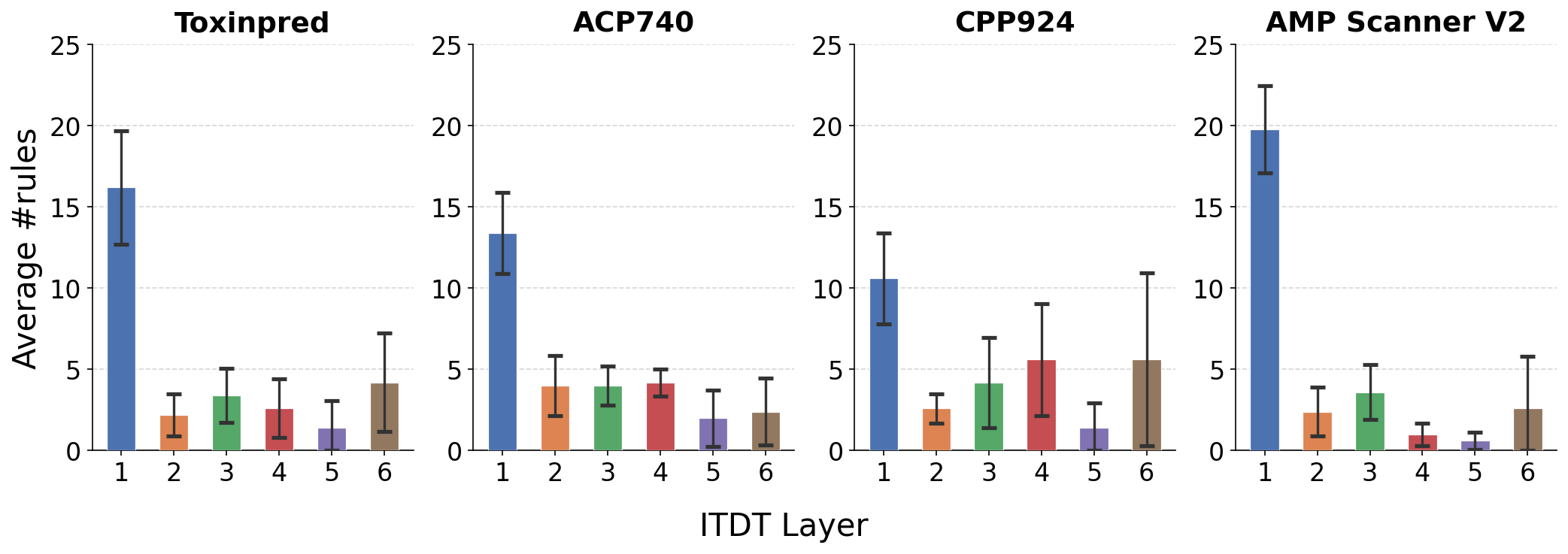}
\caption{Average number of rules learned at each ITDT layer that appear among
the 30 most important features for the final linear classifier,
averaged across seeds. A rule learned at layer $k$ can have temporal depth
$0 \leq i \leq k$.}

    \label{fig:complexity_proteins}
\end{figure}

In order to analyze the complexity of the rules learned by ITDT, we select the 30 most important rules that appear in the decision boundary of the linear classifier learned by ITDT-ESM2 and plot the average number of rules learned at each layer in Figure \ref{fig:complexity_proteins}. Note that a rule learned at layer $k$ can have temporal depth
$0 \leq i \leq k$, therefore this analysis functions as a proxy for complexity of the rules. We notice that rules originating from the first layer consistently outnumber rules from the other layers, suggesting a pattern of specialization at deeper layers.

\subsection{LLM-as-expert results across seeds}
\label{sub_llm_as_expert}
Here we provide the results with LLM-as-expert pipeline for each seed. We utilize 3 seeds for CPP924, Toxinpred 3.0 and AMP Scanner V2 and 5-fold cross-validation with ACP740 to maintain consistency with the cross-validation procedure utilized in main experiment and ablations.
\begin{figure}[H]
    \centering
    \includegraphics[width=0.5\linewidth]{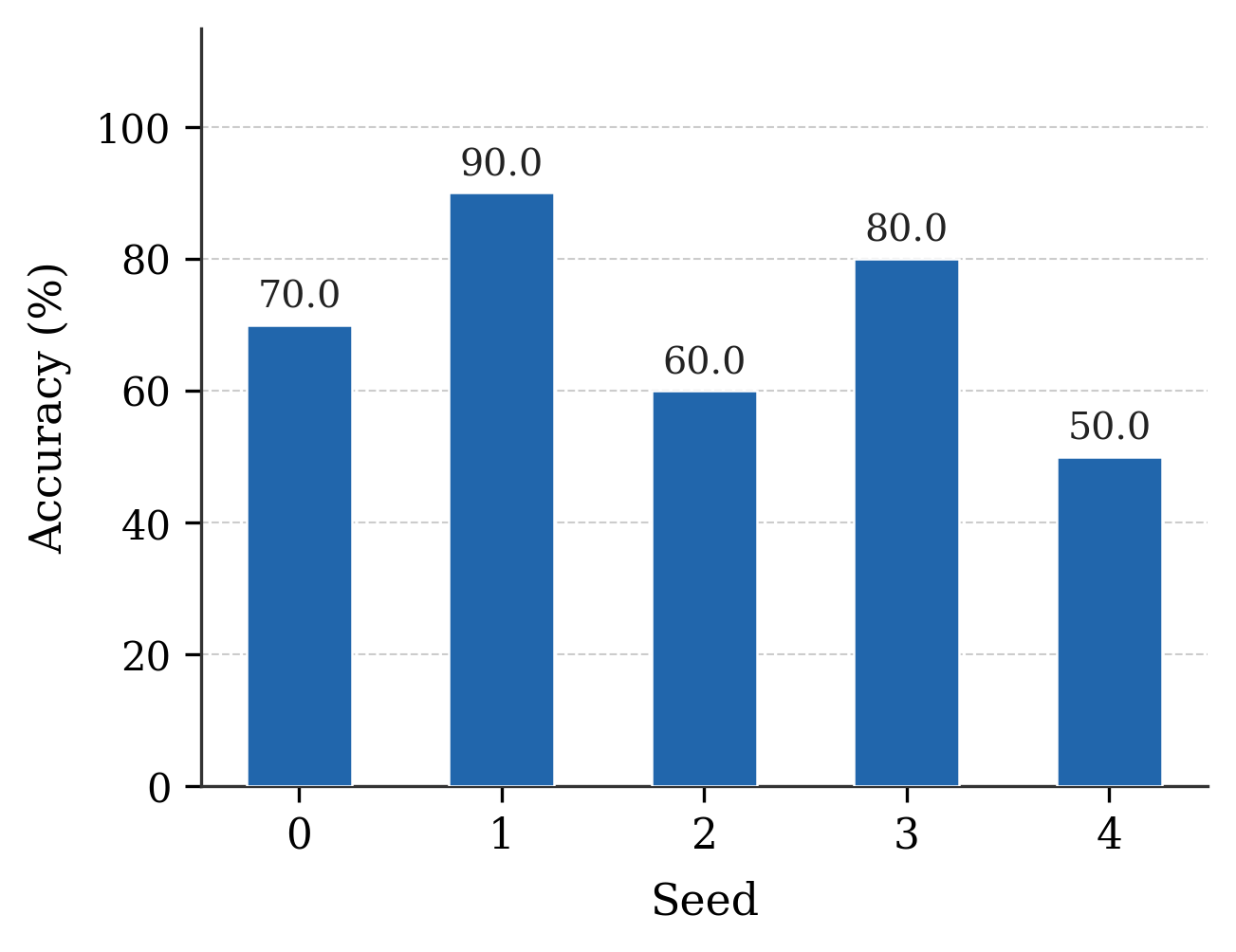}
    \caption{LLM-as-expert results for ACP740}
    \label{fig:ACP740_rules}
\end{figure}
\begin{figure}[H]
    \centering
    \includegraphics[width=0.5\linewidth]{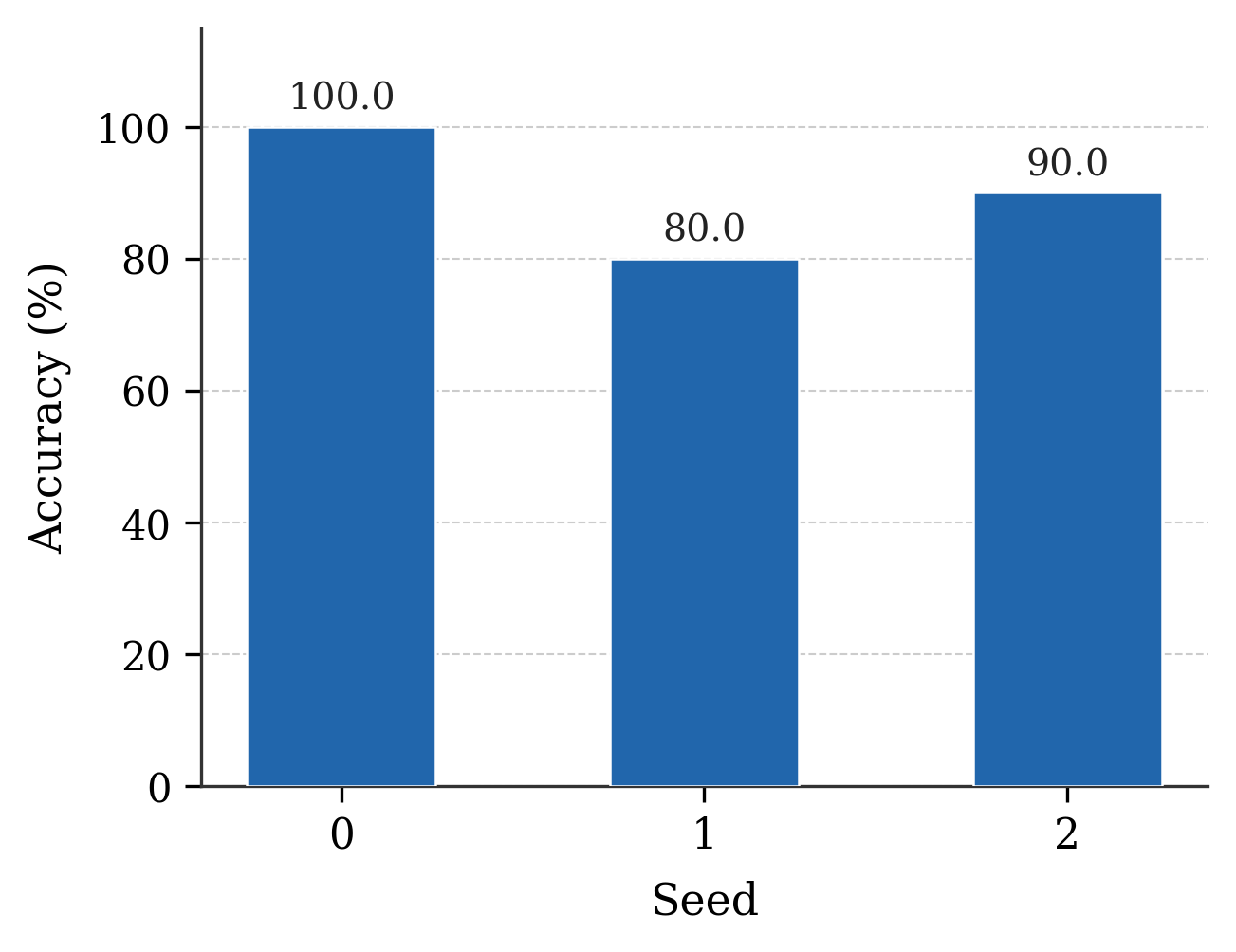}
    \caption{LLM-as-expert results for AMP Scanner V2}
    \label{fig:AMP Scanner V2_rules}
\end{figure}
\begin{figure}[H]
    \centering
    \includegraphics[width=0.5\linewidth]{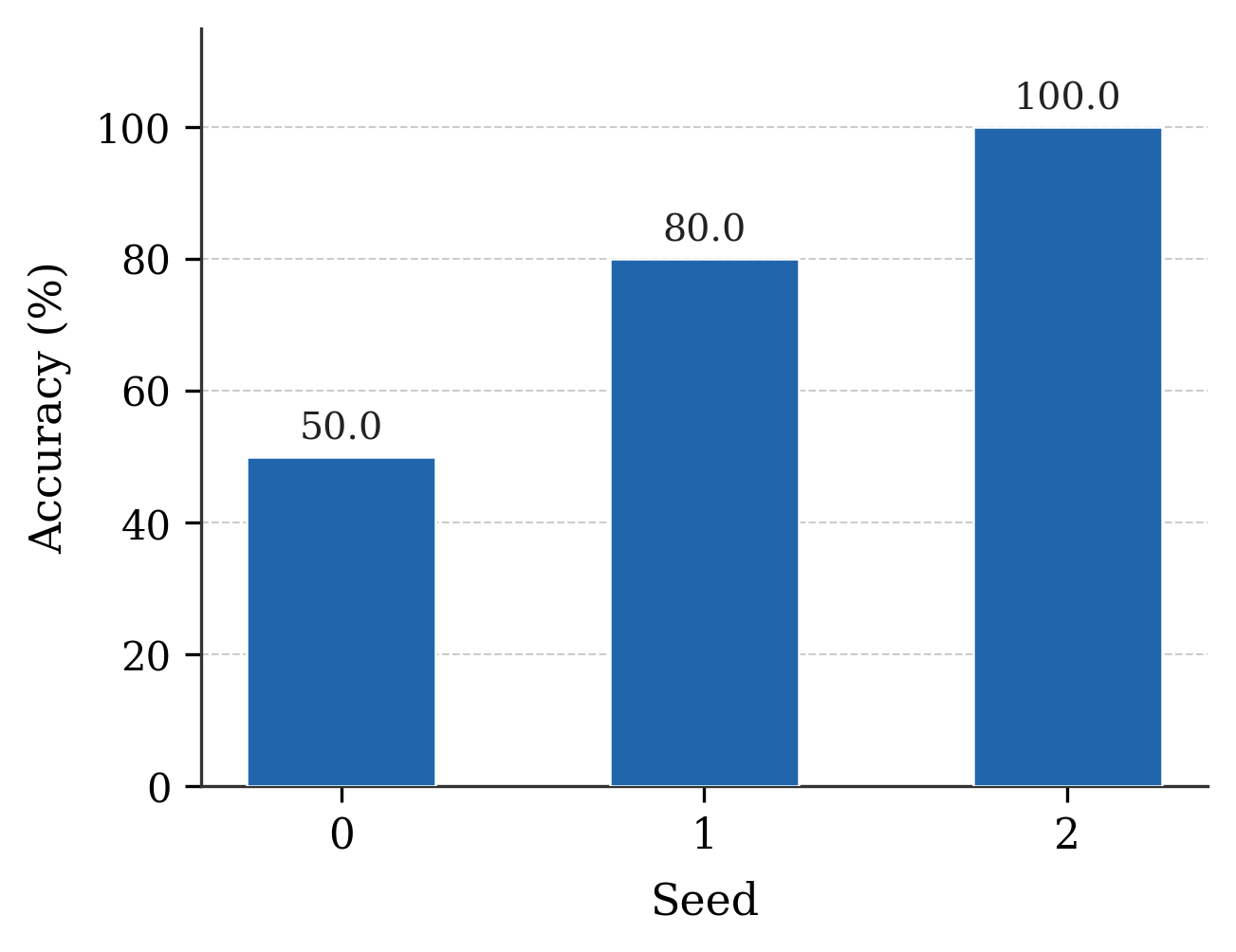}
    \caption{LLM-as-expert results for Toxinpred 3.0}
    \label{fig:Toxinpred 3.0_rules}
\end{figure}
\begin{figure}[H]
    \centering
    \includegraphics[width=0.5\linewidth]{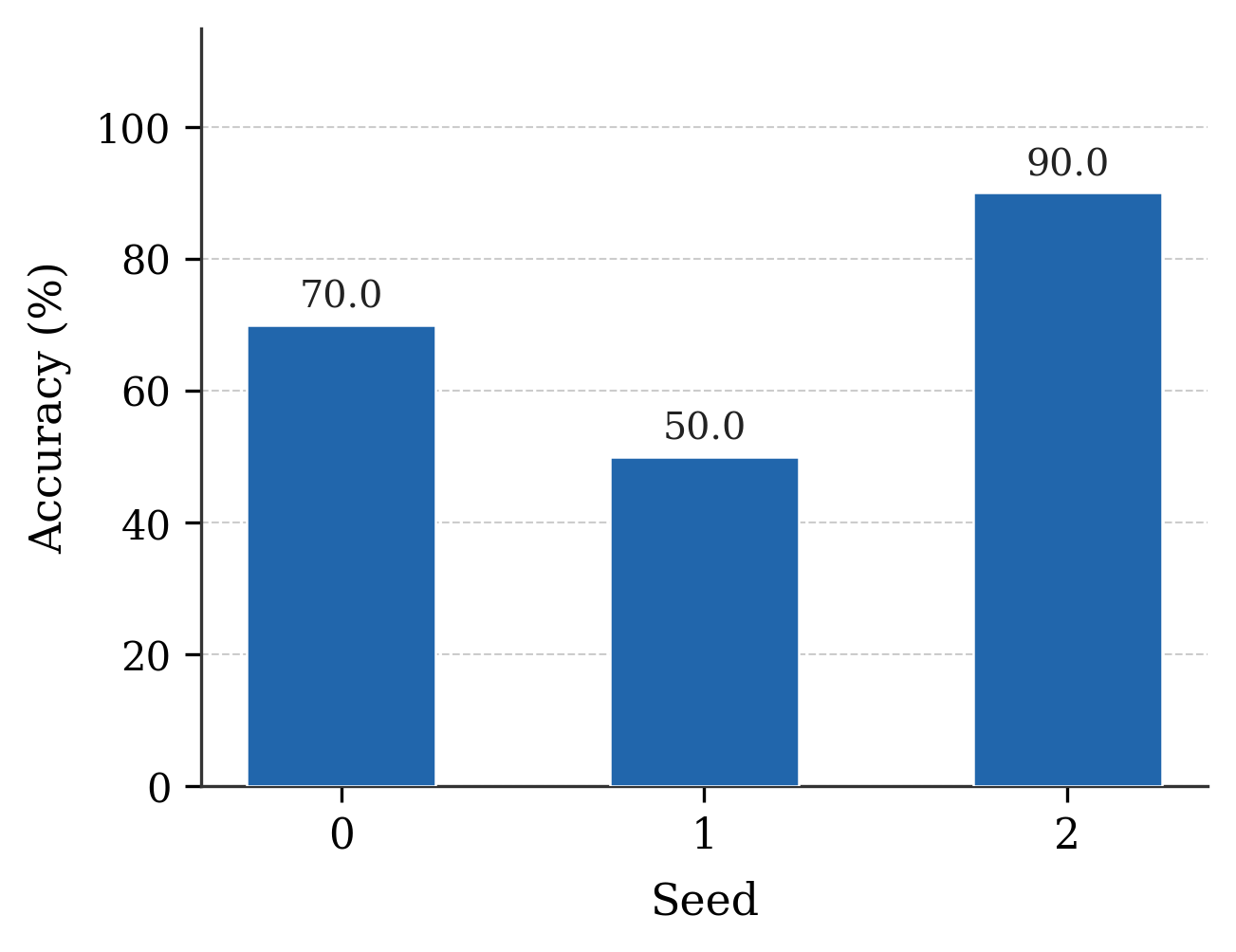}
    \caption{LLM-as-expert results for CPP924}
    \label{fig:CPP924_rules}
\end{figure}
\paragraph{LLM-as-expert accuracy by coefficient rank.}
\label{bin_llm}
To assess whether interpretability extends beyond the most extreme rules, we rank the non-zero Lasso rules of each run by absolute coefficient and report LLM-as-expert accuracy on disjoint rank bins (1--10, 11--20, 21--30), together with the aggregate over the top 30. With 70--120 active rules per dataset, the top 30 cover 25--43\% of all active rules. These results come from a separate run of the LLM-as-expert pipeline, in which rules are ranked by absolute coefficient regardless of sign; values for the top-ranked rules  therefore differ from Figure \ref{fig:llm_summary}, due to the non-determinism of the model API.

\begin{table}[h]
\centering
\caption{LLM-as-expert accuracy (mean over seeds) on disjoint bins of rules ranked by absolute Lasso coefficient.}
\label{tab:llm-bins}
\begin{tabular}{lcccc}
\toprule
Dataset & 1--10 & 11--20 & 21--30 & Top-30 \\
\midrule
ACP740         & 0.62 & 0.74 & 0.50 & 0.62 \\
ToxinPred 3.0  & 0.76 & 0.60 & 0.47 & 0.61 \\
CPP924         & 0.73 & 0.87 & 0.83 & 0.81 \\
AMP Scanner V2 & 0.93 & 0.87 & 0.72 & 0.84 \\
\bottomrule
\end{tabular}
\end{table}

On CPP924 and AMP Scanner V2, accuracy remains well above chance across all bins. On ACP740 and ToxinPred~3.0, accuracy is above chance for the top 20 rules but drops to chance level for ranks 21--30, indicating that on these datasets the interpretability captured by the LLM-as-expert is concentrated in the most predictive rules. As accuracy also varies across seeds, we read these results as an above-chance signal on average across seeds rather than a per-seed guarantee.
\subsection{Hyperparameters}
\label{subsec_hps}

\paragraph{LTL benchmark.}
The transformer model was trained with the following hyperparameters. The token embedding dimension was 64, with 8 attention heads and a feed-forward dimension of 256. Layer normalization was applied with an epsilon of $10^{-5}$, and GELU was used as the activation function. Learned positional encodings with a maximum length of 105 were employed. The model consists of a single transformer layer. Training was conducted for 50 epochs with a batch size of 64, using the AdamW optimizer with a learning rate of $10^{-4}$ and a linear decay scheduler with no warmup steps.

\paragraph{Protein tasks.}
The ESM2 models for all the protein tasks share most training hyperparameters. Batch size of 64, a learning rate of $10^{-5}$, a weight decay of $0.01$, and the AdamW optimizer. The models differ only in the number of training epochs: the model for  Toxinpred 3.0 was fine-tuned for 10 epochs, the model for CPP924 for 30, the model for AMP for 40, and the one for ACP740 for 20.
\newpage

\subsection{Prompt for LLM-as-expert pipeline}
\label{subsec: prompt}
Here we provide the prompt used for LLM-as-expert pipeline, this specific instance of the prompt is applied to the CPP924 dataset. The same prompt is used for all other tasks by just changing the details about task description.

Note that:
\begin{itemize}
    \item \textbf{Sum} is $\mathsf{Count}$ operator
    \item \textbf{Length} is $\mathsf{Count(\top)}$
    \item \textbf{Max} on finite traces $\mathsf{Max} \geq 0.5$ is $\mathsf{Eventually}$
\end{itemize}

\begin{promptbox}[System Prompt: CPP Rule Interpretation]
You are an expert computational biologist specialising in peptide
property prediction and interpretable machine learning. You are given
logical rules derived from a Cell Penetrating Peptides (CPP) vs non Cell Penetrating Peptides prediction task .

Each rule is expressed in a formal logic notation over amino-acid
features. Your task is to:
  1. Read and interpret the rule carefully.
  2. Decide whether the rule characterises an CPP (positive class)
     or a NONCPP (negative class).
  3. Provide a concise biological justification (max two sentences).

Notation guide (also provided in the user message):
  (*$\bullet$*) Q_Y          -- feature for amino acid Y at a specific position (binary)
  (*$\bullet$*) Q_Y_sum      -- count of amino acid Y across the whole sequence
  (*$\bullet$*) Q_Y_length   -- length of the sequence (only length, not composition)
  (*$\bullet$*) Q_Y_max      -- maximum value of feature Y across positions
  (*$\bullet$*) A U B        -- LTL "Until": one or more A followed by B (regex: A+B)
  (*$\bullet$*) X A          -- LTL "Next":  A holds at the next position (regex: .A)
  (*$\bullet$*) Thresholds on plain Q_Y: < 0.5 means = 0 (absent), >= 0.5 means = 1 (present)
  (*$\bullet$*) _sum / _length thresholds are real-valued counts / lengths
  (*$\bullet$*) The rule is existential (binary): it either holds or it does not

Respond ONLY with a single valid JSON object -- no markdown fences,
no extra text -- with exactly these fields:

  {
    "prediction":  "1" or "0",   // "1" = CPP (positive), "0" = NONCPP (negative)
    "explanation": "<max two sentences>"
  }
\end{promptbox}

\begin{promptbox}[User Prompt Template]
{RULE}

Do you think this is a rule that identifies a NONCPP or CPP?
Please answer with a JSON object with the following fields:

  {
    "prediction":  "1" or "0",   // "1" = CPP (positive), "0" = NONCPP (negative)
    "explanation": "<max two sentences>"
  }
\end{promptbox}

\subsection{Examples of Rules Learned by ITDT with Lasso Regression}
\label{subsec_rules_lasso}

We present examples of rules learned on protein tasks by ITDT with
Lasso regression, along with the class prediction and biological
explanation produced by the LLM-as-expert pipeline
(Section~\ref{par_RQ5}). All displayed rules were correctly
identified by the LLM. While the LLM received the raw rule
expressions as output by ITDT, we apply a minor manual
simplification here for readability.

\paragraph{ToxinPred 3.0}

\begin{description}[leftmargin=0pt, itemsep=1.2em]

  \item[\textbf{Rule 1}] \textit{Predicted: Toxic}\\
  \texttt{$F$(C\,$U$\,C)}\\[2pt]
  \textbf{Explanation:} Cysteine-rich motifs — here, at least two
  consecutive cysteines — are common in disulfide-stabilized toxic
  peptides such as venom toxins, making this pattern consistent
  with \textsc{toxic} peptides.

  \item[\textbf{Rule 2}] \textit{Predicted: Toxic}\\
  \texttt{$F$(G\,$U$\,K)}\\[2pt]
  \textbf{Explanation:} This pattern encodes a glycine run followed
  by lysine ($\text{G}^+\text{K}$), a flexible cationic motif.
  Lysine-containing flexible regions are prevalent in membrane-active
  peptides, which are more commonly classified as \textsc{toxic}.

  \item[\textbf{Rule 3}] \textit{Predicted: Non-Toxic}\\
  \texttt{$F$(Count(C) $<$ 4 $\wedge$ (($\neg$K) $\wedge$
          ($\neg$P) $\wedge$ ($\neg$G)) $U$ E)}\\[2pt]
  \textbf{Explanation:} This rule identifies peptides with low
  cysteine content that contain glutamate (E) but lack lysine,
  proline, and glycine. The presence of an acidic residue alongside
  the absence of cationic lysine is consistent with reduced
  membrane-disruptive activity, pointing toward \textsc{non-toxic}
  peptides.

\end{description}

\paragraph{AMP Scanner V2}

\begin{description}[leftmargin=0pt, itemsep=1.2em]

  \item[\textbf{Rule 1}] \textit{Predicted: AMP}\\
  \texttt{$F$(T\,$U$\,C)}\\[2pt]
  \textbf{Explanation:} This rule corresponds to a motif of one or
  more threonines followed by a cysteine ($\text{T}^+\text{C}$).
  Cysteine-containing motifs are common in many AMPs, especially
  disulfide-stabilized peptides, making this pattern indicative of
  \textsc{amp} behavior.

  \item[\textbf{Rule 2}] \textit{Predicted: Non-AMP}\\
  \texttt{$F$(D\,$U$\,G)}\\[2pt]
  \textbf{Explanation:} This rule corresponds to a motif of one or
  more aspartic acid residues followed by glycine ($\text{D}^+\text{G}$).
  Aspartic acid is negatively charged, whereas AMPs are typically
  enriched in cationic residues such as Lys and Arg to interact with
  bacterial membranes, making this pattern more consistent with
  \textsc{non-amp} peptides.

  \item[\textbf{Rule 3}] \textit{Predicted: Non-AMP}\\
  \texttt{$F$(E)}\\[2pt]
  \textbf{Explanation:} This rule flags the presence of glutamic acid
  (E), an acidic negatively charged residue, at a given position.
  Since AMPs are typically enriched in cationic residues and depleted
  in acidic ones, this feature is more consistent with
  \textsc{non-amp} peptides.

\end{description}

\paragraph{CPP924}

\begin{description}[leftmargin=0pt, itemsep=1.2em]

  \item[\textbf{Rule 1}] \textit{Predicted: CPP}\\
  \texttt{$F$(R\,$U$\,R)}\\[2pt]
  \textbf{Explanation:} This rule corresponds to a run of arginine
  residues, effectively requiring consecutive R positions.
  Arginine-rich motifs are a hallmark of many CPPs, as guanidinium
  groups promote membrane interaction and cellular uptake, making
  this pattern consistent with \textsc{cpp} peptides.

  \item[\textbf{Rule 2}] \textit{Predicted: CPP}\\
  \texttt{$F$(K\,$U$\,K)}\\[2pt]
  \textbf{Explanation:} This rule indicates a stretch of lysine
  residues, effectively requiring consecutive K-rich positions.
  Lysine is positively charged, and cationic residues are strongly
  associated with \textsc{cpp} membrane interaction and uptake.

  \item[\textbf{Rule 3}] \textit{Predicted: Non-CPP}\\
  \texttt{$F$(($\neg$R $\wedge$ $\neg$K $\wedge$ $\neg$P $\wedge$
          $\neg$L)\,$U$\,M)}\\[2pt]
  \textbf{Explanation:} This rule describes a stretch lacking
  arginine, lysine, proline, and leucine before a methionine.
  The absence of cationic residues typically important for membrane
  interaction makes this pattern more consistent with
  \textsc{non-cpp} peptides.

\end{description}

\paragraph{ACP740}

\begin{description}[leftmargin=0pt, itemsep=1.2em]

  \item[\textbf{Rule 1}] \textit{Predicted: ACP}\\
  \texttt{$F$(Count(C) $<$ 3 $\wedge$ Length $<$ 25 $\wedge$
          L\,$U$\,P)}\\[2pt]
  \textbf{Explanation:} This rule describes a short peptide with low
  cysteine content and a leucine-to-proline motif
  ($\text{L}^+\text{P}$). Short hydrophobic motifs involving leucine
  and proline are compatible with membrane-interacting ACPs, while
  low cysteine content avoids disulfide-rich non-ACP-like patterns,
  making this consistent with \textsc{acp} peptides.

  \item[\textbf{Rule 2}] \textit{Predicted: ACP}\\
  \texttt{$F$(X\,Y)}\\[2pt]
  \textbf{Explanation:} This rule indicates a tyrosine at the next
  sequence position, effectively capturing a positional Tyr feature.
  Aromatic residues such as tyrosine can enhance membrane interactions
  and hydrophobic anchoring, properties often associated with
  \textsc{acp} activity.

  \item[\textbf{Rule 3}] \textit{Predicted: ACP}\\
  \texttt{$F$(F\,$U$\,L $\wedge$ Length $<$ 25 $\wedge$
          Count(C) $<$ 4)}\\[2pt]
  \textbf{Explanation:} This rule captures a short peptide
  ($\leq$24 residues) with limited cysteine content and a
  hydrophobic F$^+$L motif. Such short aromatic-hydrophobic motifs
  are consistent with amphipathic membrane-disruptive
  \textsc{acp} peptides.

\end{description}

%% file: main.bbl
\begin{thebibliography}{58}
\providecommand{\natexlab}[1]{#1}
\providecommand{\url}[1]{\texttt{#1}}
\expandafter\ifx\csname urlstyle\endcsname\relax
  \providecommand{\doi}[1]{doi: #1}\else
  \providecommand{\doi}{doi: \begingroup \urlstyle{rm}\Url}\fi

\bibitem[Vaswani et~al.(2017)Vaswani, Shazeer, Parmar, Uszkoreit, Jones, Gomez,
  Kaiser, and Polosukhin]{vaswani2017attention}
Ashish Vaswani, Noam Shazeer, Niki Parmar, Jakob Uszkoreit, Llion Jones,
  Aidan~N Gomez, Lukasz Kaiser, and Illia Polosukhin.
\newblock Attention is all you need.
\newblock In \emph{Advances in neural information processing systems}, pages
  5998--6008, 2017.
\newblock URL \url{http://arxiv.org/abs/1706.03762}.

\bibitem[Bereska and Gavves(2024)]{bereska2024mechanistic}
Leonard Bereska and Stratis Gavves.
\newblock Mechanistic interpretability for {AI} safety -- a review.
\newblock \emph{Transactions on Machine Learning Research}, 2024.
\newblock ISSN 2835-8856.
\newblock URL \url{https://openreview.net/forum?id=ePUVetPKu6}.
\newblock Survey Certification, Expert Certification.

\bibitem[Adams et~al.(2025)Adams, Bai, Lee, Yu, and AlQuraishi]{adams2025from}
Etowah Adams, Liam Bai, Minji Lee, Yiyang Yu, and Mohammed AlQuraishi.
\newblock From mechanistic interpretability to mechanistic biology: Training,
  evaluating, and interpreting sparse autoencoders on protein language models.
\newblock In \emph{Forty-second International Conference on Machine Learning},
  2025.
\newblock URL \url{https://openreview.net/forum?id=zdOGBRQEbz}.

\bibitem[Wen et~al.(2023)Wen, Li, Liu, and Risteski]{wen2023transformers}
Kaiyue Wen, Yuchen Li, Bingbin Liu, and Andrej Risteski.
\newblock Transformers are uninterpretable with myopic methods: a case study
  with bounded {Dyck} grammars.
\newblock In \emph{Thirty-seventh Conference on Neural Information Processing
  Systems}, 2023.
\newblock URL \url{https://openreview.net/forum?id=OitmaxSAUu}.

\bibitem[Huben et~al.(2024)Huben, Cunningham, Smith, Ewart, and
  Sharkey]{huben2024sparse}
Robert Huben, Hoagy Cunningham, Logan~Riggs Smith, Aidan Ewart, and Lee
  Sharkey.
\newblock Sparse autoencoders find highly interpretable features in language
  models.
\newblock In \emph{The Twelfth International Conference on Learning
  Representations}, 2024.
\newblock URL \url{https://openreview.net/forum?id=F76bwRSLeK}.

\bibitem[Gao et~al.(2025)Gao, la~Tour, Tillman, Goh, Troll, Radford, Sutskever,
  Leike, and Wu]{gao2025scaling}
Leo Gao, Tom~Dupre la~Tour, Henk Tillman, Gabriel Goh, Rajan Troll, Alec
  Radford, Ilya Sutskever, Jan Leike, and Jeffrey Wu.
\newblock Scaling and evaluating sparse autoencoders.
\newblock In \emph{The Thirteenth International Conference on Learning
  Representations}, 2025.
\newblock URL \url{https://openreview.net/forum?id=tcsZt9ZNKD}.

\bibitem[Marks et~al.(2025)Marks, Rager, Michaud, Belinkov, Bau, and
  Mueller]{marks2025sparse}
Samuel Marks, Can Rager, Eric~J Michaud, Yonatan Belinkov, David Bau, and Aaron
  Mueller.
\newblock Sparse feature circuits: Discovering and editing interpretable causal
  graphs in language models.
\newblock In \emph{The Thirteenth International Conference on Learning
  Representations}, 2025.
\newblock URL \url{https://openreview.net/forum?id=I4e82CIDxv}.

\bibitem[Barcelo et~al.(2024)Barcelo, Kozachinskiy, Lin, and
  Podolskii]{barcelo2024logical}
Pablo Barcelo, Alexander Kozachinskiy, Anthony~Widjaja Lin, and Vladimir
  Podolskii.
\newblock Logical languages accepted by transformer encoders with hard
  attention.
\newblock In \emph{The Twelfth International Conference on Learning
  Representations}, 2024.
\newblock URL \url{https://openreview.net/forum?id=gbrHZq07mq}.

\bibitem[Yang et~al.(2024)Yang, Chiang, and Angluin]{Star_free}
Andy Yang, David Chiang, and Dana Angluin.
\newblock Masked hard-attention transformers recognize exactly the star-free
  languages.
\newblock In A.~Globerson, L.~Mackey, D.~Belgrave, A.~Fan, U.~Paquet,
  J.~Tomczak, and C.~Zhang, editors, \emph{Advances in Neural Information
  Processing Systems}, volume~37, pages 10202--10235. Curran Associates, Inc.,
  2024.
\newblock \doi{10.52202/079017-0327}.
\newblock URL
  \url{https://proceedings.neurips.cc/paper_files/paper/2024/file/13d7f172259b11b230cc5da8768abc5f-Paper-Conference.pdf}.

\bibitem[Li and Cotterell(2025)]{li2025characterizing}
Jiaoda Li and Ryan Cotterell.
\newblock Characterizing the expressivity of fixed-precision transformer
  language models.
\newblock In \emph{The Thirty-ninth Annual Conference on Neural Information
  Processing Systems}, 2025.
\newblock URL \url{https://openreview.net/forum?id=29LwAgLFpj}.

\bibitem[Clarke et~al.(1999)Clarke, Grumberg, and Peled]{ClGP99-Mc}
Edmund~M Clarke, Orna Grumberg, and Doron~A. Peled.
\newblock \emph{Model checking}.
\newblock MIT Press, London, Cambridge, 1999.
\newblock ISBN 0-262-03270-8.

\bibitem[Dwyer et~al.(1998)Dwyer, Avrunin, and Corbett]{10.1145/298595.298598}
Matthew~B. Dwyer, George~S. Avrunin, and James~C. Corbett.
\newblock Property specification patterns for finite-state verification.
\newblock In \emph{Proceedings of the Second Workshop on Formal Methods in
  Software Practice}, FMSP '98, pages 7--15, New York, NY, USA, 1998.
  Association for Computing Machinery.
\newblock ISBN 0897919548.
\newblock \doi{10.1145/298595.298598}.
\newblock URL \url{https://doi.org/10.1145/298595.298598}.

\bibitem[Neider and Gavran(2018)]{DBLP:conf/fmcad/NeiderG18}
Daniel Neider and Ivan Gavran.
\newblock Learning linear temporal properties.
\newblock In Nikolaj~S. Bj{\o}rner and Arie Gurfinkel, editors, \emph{2018
  Formal Methods in Computer Aided Design, {FMCAD} 2018, Austin, TX, USA,
  October 30 - November 2, 2018}, pages 1--10. {IEEE}, 2018.
\newblock \doi{10.23919/FMCAD.2018.8603016}.
\newblock URL \url{https://doi.org/10.23919/FMCAD.2018.8603016}.

\bibitem[Bathie et~al.(2026)Bathie, Fijalkow, Matricon, Mouillon, and
  Vandenhove]{TACAS_Benchmark}
Gabriel Bathie, Nathana{\"e}l Fijalkow, Th{\'e}o Matricon, Baptiste Mouillon,
  and Pierre Vandenhove.
\newblock {LTL}$_f$ learning meets {Boolean} set cover.
\newblock In Sebastian Junges and Guy Katz, editors, \emph{Tools and Algorithms
  for the Construction and Analysis of Systems}, pages 480--501, Cham, 2026.
  Springer Nature Switzerland.

\bibitem[Teufel et~al.(2022)Teufel, Almagro~Armenteros, Johansen, G{\'i}slason,
  Pihl, Tsirigos, Winther, Brunak, von Heijne, and
  Nielsen]{teufel_signalp_2022}
Felix Teufel, Jos{\'e}~Juan Almagro~Armenteros, Alexander~Rosenberg Johansen,
  Magn{\'u}s~Halld{\'o}r G{\'i}slason, Silas~Irby Pihl, Konstantinos~D.
  Tsirigos, Ole Winther, S{\o}ren Brunak, Gunnar von Heijne, and Henrik
  Nielsen.
\newblock {SignalP} 6.0 predicts all five types of signal peptides using
  protein language models.
\newblock \emph{Nature Biotechnology}, 40\penalty0 (7):\penalty0 1023--1025,
  July 2022.
\newblock ISSN 1546-1696.
\newblock \doi{10.1038/s41587-021-01156-3}.
\newblock URL \url{https://www.nature.com/articles/s41587-021-01156-3}.

\bibitem[Rathore et~al.(2024)Rathore, Choudhury, Arora, Tijare, and
  Raghava]{rathore_toxinpred_2024}
Anand~Singh Rathore, Shubham Choudhury, Akanksha Arora, Purva Tijare, and
  Gajendra P.~S. Raghava.
\newblock {ToxinPred} 3.0: {An} improved method for predicting the toxicity of
  peptides.
\newblock \emph{Computers in Biology and Medicine}, 179:\penalty0 108926,
  September 2024.
\newblock ISSN 1879-0534.
\newblock \doi{10.1016/j.compbiomed.2024.108926}.

\bibitem[Yi et~al.(2019)Yi, You, Zhou, Cheng, Li, Jiang, and
  Chen]{yi_acp-dl:_2019}
Hai-Cheng Yi, Zhu-Hong You, Xi~Zhou, Li~Cheng, Xiao Li, Tong-Hai Jiang, and
  Zhan-Heng Chen.
\newblock {ACP}-{DL}: {A} {Deep} {Learning} {Long} {Short}-{Term} {Memory}
  {Model} to {Predict} {Anticancer} {Peptides} {Using} {High}-{Efficiency}
  {Feature} {Representation}.
\newblock \emph{Molecular Therapy - Nucleic Acids}, 17:\penalty0 1--9,
  September 2019.
\newblock ISSN 2162-2531.
\newblock \doi{10.1016/j.omtn.2019.04.025}.
\newblock URL
  \url{https://www.sciencedirect.com/science/article/pii/S2162253119300988}.

\bibitem[Wei et~al.(2017)Wei, Tang, and Zou]{wei_skipcpp-pred:_2017}
Leyi Wei, Jijun Tang, and Quan Zou.
\newblock {SkipCPP}-{Pred}: an improved and promising sequence-based predictor
  for predicting cell-penetrating peptides.
\newblock \emph{BMC Genomics}, 18\penalty0 (7):\penalty0 742, October 2017.
\newblock ISSN 1471-2164.
\newblock \doi{10.1186/s12864-017-4128-1}.
\newblock URL \url{https://doi.org/10.1186/s12864-017-4128-1}.

\bibitem[Lin et~al.(2023)Lin, Akin, Rao, Hie, Zhu, Lu, Smetanin, Verkuil,
  Kabeli, Shmueli, Dos Santos~Costa, Fazel-Zarandi, Sercu, Candido, and
  Rives]{lin_evolutionary-scale_2023}
Zeming Lin, Halil Akin, Roshan Rao, Brian Hie, Zhongkai Zhu, Wenting Lu, Nikita
  Smetanin, Robert Verkuil, Ori Kabeli, Yaniv Shmueli, Allan Dos Santos~Costa,
  Maryam Fazel-Zarandi, Tom Sercu, Salvatore Candido, and Alexander Rives.
\newblock Evolutionary-scale prediction of atomic-level protein structure with
  a language model.
\newblock \emph{Science}, 379\penalty0 (6637):\penalty0 1123--1130, March 2023.
\newblock ISSN 0036-8075, 1095-9203.
\newblock \doi{10.1126/science.ade2574}.
\newblock URL \url{https://www.science.org/doi/10.1126/science.ade2574}.

\bibitem[Hahn(2020)]{DBLP:journals/tacl/Hahn20}
Michael Hahn.
\newblock Theoretical limitations of self-attention in neural sequence models.
\newblock \emph{Trans. Assoc. Comput. Linguistics}, 8:\penalty0 156--171, 2020.

\bibitem[Yao et~al.(2021)Yao, Peng, Papadimitriou, and
  Narasimhan]{DBLP:conf/acl/YaoPPN20}
Shunyu Yao, Binghui Peng, Christos~H. Papadimitriou, and Karthik Narasimhan.
\newblock Self-attention networks can process bounded hierarchical languages.
\newblock In \emph{ACL/IJCNLP}, pages 3770--3785, 2021.

\bibitem[P{\'{e}}rez et~al.(2021)P{\'{e}}rez, Barcel{\'{o}}, and
  Marinkovic]{DBLP:journals/jmlr/PerezBM21}
Jorge P{\'{e}}rez, Pablo Barcel{\'{o}}, and Javier Marinkovic.
\newblock Attention is {Turing}-complete.
\newblock \emph{J. Mach. Learn. Res.}, 22:\penalty0 75:1--75:35, 2021.

\bibitem[Weiss et~al.(2021)Weiss, Goldberg, and
  Yahav]{DBLP:conf/icml/WeissGY21}
Gail Weiss, Yoav Goldberg, and Eran Yahav.
\newblock Thinking like transformers.
\newblock In \emph{ICML}, volume 139, pages 11080--11090, 2021.

\bibitem[Hao et~al.(2022)Hao, Angluin, and Frank]{DBLP:journals/tacl/HaoAF22}
Yiding Hao, Dana Angluin, and Robert Frank.
\newblock Formal language recognition by hard attention transformers:
  Perspectives from circuit complexity.
\newblock \emph{Trans. Assoc. Comput. Linguistics}, 10:\penalty0 800--810,
  2022.

\bibitem[Chiang and Cholak(2022)]{DBLP:conf/acl/0001C22}
David Chiang and Peter Cholak.
\newblock Overcoming a theoretical limitation of self-attention.
\newblock In \emph{ACL}, pages 7654--7664, 2022.

\bibitem[Bhattamishra et~al.(2020)Bhattamishra, Ahuja, and
  Goyal]{DBLP:conf/emnlp/BhattamishraAG20}
Satwik Bhattamishra, Kabir Ahuja, and Navin Goyal.
\newblock On the ability and limitations of transformers to recognize formal
  languages.
\newblock In \emph{EMNLP}, pages 7096--7116, 2020.

\bibitem[Chiang et~al.(2023)Chiang, Cholak, and
  Pillay]{DBLP:conf/icml/0001CP23}
David Chiang, Peter Cholak, and Anand Pillay.
\newblock Tighter bounds on the expressivity of transformer encoders.
\newblock In \emph{ICML}, volume 202, pages 5544--5562. {PMLR}, 2023.

\bibitem[Yang et~al.(2026)Yang, Strobl, Chiang, and
  Angluin]{journals/corr/abs-2412-09925}
Andy Yang, Lena Strobl, David Chiang, and Dana Angluin.
\newblock Simulating hard attention using soft attention.
\newblock \emph{Trans. Assoc. Comput. Linguistics}, 14:\penalty0 147--166,
  2026.
\newblock \doi{10.1162/TACL.A.597}.
\newblock URL \url{https://doi.org/10.1162/tacl.a.597}.

\bibitem[Olah et~al.(2020)Olah, Cammarata, Schubert, Goh, Petrov, and
  Carter]{olah2020zoom}
Chris Olah, Nick Cammarata, Ludwig Schubert, Gabriel Goh, Michael Petrov, and
  Shan Carter.
\newblock Zoom in: An introduction to circuits.
\newblock \emph{Distill}, 2020.
\newblock \doi{10.23915/distill.00024.001}.
\newblock https://distill.pub/2020/circuits/zoom-in.

\bibitem[Elhage et~al.(2021)Elhage, Nanda, Olsson, Henighan, Joseph, Mann,
  Askell, Bai, Chen, Conerly, DasSarma, Drain, Ganguli, Hatfield-Dodds,
  Hernandez, Jones, Kernion, Lovitt, Ndousse, Amodei, Brown, Clark, Kaplan,
  McCandlish, and Olah]{elhage2021mathematical}
Nelson Elhage, Neel Nanda, Catherine Olsson, Tom Henighan, Nicholas Joseph, Ben
  Mann, Amanda Askell, Yuntao Bai, Anna Chen, Tom Conerly, Nova DasSarma, Dawn
  Drain, Deep Ganguli, Zac Hatfield-Dodds, Danny Hernandez, Andy Jones, Jackson
  Kernion, Liane Lovitt, Kamal Ndousse, Dario Amodei, Tom Brown, Jack Clark,
  Jared Kaplan, Sam McCandlish, and Chris Olah.
\newblock A mathematical framework for transformer circuits.
\newblock \emph{Transformer Circuits Thread}, 2021.
\newblock https://transformer-circuits.pub/2021/framework/index.html.

\bibitem[Clark et~al.(2019)Clark, Khandelwal, Levy, and Manning]{clark2019what}
Kevin Clark, Urvashi Khandelwal, Omer Levy, and Christopher~D. Manning.
\newblock What does {BERT} look at? {An} analysis of {BERT}{'}s attention.
\newblock In Tal Linzen, Grzegorz Chrupa{\l}a, Yonatan Belinkov, and Dieuwke
  Hupkes, editors, \emph{Proceedings of the 2019 ACL Workshop BlackboxNLP:
  Analyzing and Interpreting Neural Networks for NLP}, pages 276--286,
  Florence, Italy, August 2019. Association for Computational Linguistics.
\newblock \doi{10.18653/v1/W19-4828}.
\newblock URL \url{https://aclanthology.org/W19-4828/}.

\bibitem[Michel et~al.(2019)Michel, Levy, and Neubig]{michel2019sixteen}
Paul Michel, Omer Levy, and Graham Neubig.
\newblock Are sixteen heads really better than one?
\newblock In H.~Wallach, H.~Larochelle, A.~Beygelzimer, F.~d\textquotesingle
  Alch\'{e}-Buc, E.~Fox, and R.~Garnett, editors, \emph{Advances in Neural
  Information Processing Systems}, volume~32. Curran Associates, Inc., 2019.
\newblock URL
  \url{https://proceedings.neurips.cc/paper_files/paper/2019/file/2c601ad9d2ff9bc8b282670cdd54f69f-Paper.pdf}.

\bibitem[Geva et~al.(2021)Geva, Schuster, Berant, and
  Levy]{geva2021transformer}
Mor Geva, Roei Schuster, Jonathan Berant, and Omer Levy.
\newblock Transformer feed-forward layers are key-value memories.
\newblock In Marie-Francine Moens, Xuanjing Huang, Lucia Specia, and Scott
  Wen-tau Yih, editors, \emph{Proceedings of the 2021 Conference on Empirical
  Methods in Natural Language Processing}, pages 5484--5495, Online and Punta
  Cana, Dominican Republic, November 2021. Association for Computational
  Linguistics.
\newblock \doi{10.18653/v1/2021.emnlp-main.446}.
\newblock URL \url{https://aclanthology.org/2021.emnlp-main.446/}.

\bibitem[Vig et~al.(2020)Vig, Gehrmann, Belinkov, Qian, Nevo, Singer, and
  Shieber]{vig2020investigating}
Jesse Vig, Sebastian Gehrmann, Yonatan Belinkov, Sharon Qian, Daniel Nevo,
  Yaron Singer, and Stuart Shieber.
\newblock Investigating gender bias in language models using causal mediation
  analysis.
\newblock In H.~Larochelle, M.~Ranzato, R.~Hadsell, M.F. Balcan, and H.~Lin,
  editors, \emph{Advances in Neural Information Processing Systems}, volume~33,
  pages 12388--12401. Curran Associates, Inc., 2020.
\newblock URL
  \url{https://proceedings.neurips.cc/paper_files/paper/2020/file/92650b2e92217715fe312e6fa7b90d82-Paper.pdf}.

\bibitem[Meng et~al.(2022)Meng, Bau, Andonian, and Belinkov]{meng2022locating}
Kevin Meng, David Bau, Alex Andonian, and Yonatan Belinkov.
\newblock Locating and editing factual associations in {GPT}.
\newblock In S.~Koyejo, S.~Mohamed, A.~Agarwal, D.~Belgrave, K.~Cho, and A.~Oh,
  editors, \emph{Advances in Neural Information Processing Systems}, volume~35,
  pages 17359--17372. Curran Associates, Inc., 2022.
\newblock URL
  \url{https://proceedings.neurips.cc/paper_files/paper/2022/file/6f1d43d5a82a37e89b0665b33bf3a182-Paper-Conference.pdf}.

\bibitem[Wang et~al.(2023)Wang, Variengien, Conmy, Shlegeris, and
  Steinhardt]{wang2023interpretability}
Kevin~Ro Wang, Alexandre Variengien, Arthur Conmy, Buck Shlegeris, and Jacob
  Steinhardt.
\newblock Interpretability in the wild: a circuit for indirect object
  identification in {GPT}-2 small.
\newblock In \emph{The Eleventh International Conference on Learning
  Representations}, 2023.
\newblock URL \url{https://openreview.net/forum?id=NpsVSN6o4ul}.

\bibitem[Gurnee et~al.(2023)Gurnee, Nanda, Pauly, Harvey, Troitskii, and
  Bertsimas]{gurnee2023finding}
Wes Gurnee, Neel Nanda, Matthew Pauly, Katherine Harvey, Dmitrii Troitskii, and
  Dimitris Bertsimas.
\newblock Finding neurons in a haystack: Case studies with sparse probing.
\newblock \emph{Transactions on Machine Learning Research}, 2023.
\newblock ISSN 2835-8856.
\newblock URL \url{https://openreview.net/forum?id=JYs1R9IMJr}.

\bibitem[Chon and Andreopoulos(2026)]{Chon2026.05.29.727021}
Paul Chon and William~B. Andreopoulos.
\newblock Mechanistic interpretability for protein language models: A
  validation framework.
\newblock \emph{bioRxiv}, 2026.
\newblock \doi{10.64898/2026.05.29.727021}.
\newblock URL
  \url{https://www.biorxiv.org/content/early/2026/06/02/2026.05.29.727021}.

\bibitem[Pomerants et~al.(2026)Pomerants, Nikankin, Reusch, Tsaban,
  Schueler-Furman, and Belinkov]{pmlr-v306-pomerants26a}
Gal Pomerants, Yaniv Nikankin, Anja Reusch, Tomer Tsaban, Ora Schueler-Furman,
  and Yonatan Belinkov.
\newblock Induction meets biology: Mechanisms of repeat detection in protein
  language models.
\newblock In Tong Zhang, Miroslav Dudik, Martin Jaggi, Alekh Agarwal, Sharon
  Li, Dale Schuurmans, Jerry Zhu, Felix Berkenkamp, Hanze Dong, and Alberto
  Bietti, editors, \emph{Proceedings of the 43rd International Conference on
  Machine Learning}, volume 306 of \emph{Proceedings of Machine Learning
  Research}, pages 99094--99137. PMLR, 06--11 Jul 2026.
\newblock URL \url{https://proceedings.mlr.press/v306/pomerants26a.html}.

\bibitem[Tsui et~al.(2026)Tsui, Talreja, Saeedi, and
  Aghazadeh]{tsui2026protein}
Darin Tsui, Kunal Talreja, Daniel Saeedi, and Amirali Aghazadeh.
\newblock Protein circuit tracing via cross-layer transcoders.
\newblock In \emph{Forty-third International Conference on Machine Learning},
  2026.
\newblock URL \url{https://openreview.net/forum?id=Ki0eWT1sFS}.

\bibitem[Ragno et~al.(2025)Ragno, Plantevit, and Robardet]{ragno2025logic}
Alessio Ragno, Marc Plantevit, and C{\'e}line Robardet.
\newblock On logic-based self-explainable graph neural networks.
\newblock In \emph{The Thirty-ninth Annual Conference on Neural Information
  Processing Systems}, 2025.

\bibitem[Morris and Horrocks(2025)]{morris2025sound}
Matthew Morris and Ian Horrocks.
\newblock Sound logical explanations for mean aggregation graph neural
  networks.
\newblock In \emph{The Thirty-ninth Annual Conference on Neural Information
  Processing Systems}, 2025.
\newblock URL \url{https://openreview.net/forum?id=7TY89cqLfE}.

\bibitem[Negishi et~al.(2025)Negishi, G{\"a}rtner, and
  Welke]{negishi2025wilting}
Masahiro Negishi, Thomas G{\"a}rtner, and Pascal Welke.
\newblock {WILT}ing trees: Interpreting the distance between {MPNN} embeddings.
\newblock In \emph{Forty-second International Conference on Machine Learning},
  2025.
\newblock URL \url{https://openreview.net/forum?id=lflqQWP1jy}.

\bibitem[Pluska et~al.(2024)Pluska, Welke, G\"{a}rtner, and
  Malhotra]{pluska2024logical}
Alexander Pluska, Pascal Welke, Thomas G\"{a}rtner, and Sagar Malhotra.
\newblock Logical distillation of graph neural networks.
\newblock In \emph{Proceedings of the 21st International Conference on
  Principles of Knowledge Representation and Reasoning}, KR '24, 2024.
\newblock ISBN 978-1-956792-05-8.
\newblock \doi{10.24963/kr.2024/86}.
\newblock URL \url{https://doi.org/10.24963/kr.2024/86}.

\bibitem[Breiman et~al.(1984)Breiman, Friedman, Olshen, and Stone]{CART}
Leo Breiman, Jerome~H. Friedman, Richard~A. Olshen, and Charles~J. Stone.
\newblock \emph{Classification and Regression Trees}.
\newblock Wadsworth, Belmont, CA, 1984.
\newblock ISBN 0-534-98053-8.

\bibitem[Skean et~al.(2025)Skean, Arefin, Zhao, Patel, Naghiyev, LeCun, and
  Shwartz-Ziv]{skean2025layer}
Oscar Skean, Md~Rifat Arefin, Dan Zhao, Niket~Nikul Patel, Jalal Naghiyev, Yann
  LeCun, and Ravid Shwartz-Ziv.
\newblock Layer by layer: Uncovering hidden representations in language models.
\newblock In \emph{Forty-second International Conference on Machine Learning},
  2025.
\newblock URL \url{https://openreview.net/forum?id=WGXb7UdvTX}.

\bibitem[Zhang et~al.(2023)Zhang, Wei, Ye, Zhang, Teng, Li, Jin, Kim, Sakurai,
  Cui, Manavalan, and Wei]{ccp_adopters:_2023}
Xin Zhang, Lesong Wei, Xiucai Ye, Kai Zhang, Saisai Teng, Zhongshen Li, Junru
  Jin, Min~Jae Kim, Tetsuya Sakurai, Lizhen Cui, Balachandran Manavalan, and
  Leyi Wei.
\newblock {SiameseCPP}: a sequence-based {Siamese} network to predict
  cell-penetrating peptides by contrastive learning.
\newblock \emph{Briefings in Bioinformatics}, 24\penalty0 (1):\penalty0
  bbac545, January 2023.
\newblock ISSN 1467-5463, 1477-4054.
\newblock \doi{10.1093/bib/bbac545}.
\newblock URL
  \url{https://academic.oup.com/bib/article/doi/10.1093/bib/bbac545/6958502}.

\bibitem[Shi et~al.(2024)Shi, Xiong, Wang, Deng, Wang, Jing, and
  Gao]{cpp_adopters:_2024}
Kexin Shi, Yuanpeng Xiong, Yu~Wang, Yifan Deng, Wenjia Wang, Bingyi Jing, and
  Xin Gao.
\newblock {PractiCPP}: a deep learning approach tailored for extremely
  imbalanced datasets in cell-penetrating peptide prediction.
\newblock \emph{Bioinformatics}, 40\penalty0 (2):\penalty0 btae058, February
  2024.
\newblock ISSN 1367-4803, 1367-4811.
\newblock \doi{10.1093/bioinformatics/btae058}.
\newblock URL
  \url{https://academic.oup.com/bioinformatics/article/doi/10.1093/bioinformatics/btae058/7596624}.

\bibitem[Sharma et~al.(2022)Sharma, Naorem, Jain, and
  Raghava]{toxinpred2:_2022}
Neelam Sharma, Leimarembi~Devi Naorem, Shipra Jain, and Gajendra P~S Raghava.
\newblock {ToxinPred2}: an improved method for predicting toxicity of proteins.
\newblock \emph{Briefings in Bioinformatics}, 23\penalty0 (5):\penalty0
  bbac174, September 2022.
\newblock ISSN 1467-5463, 1477-4054.
\newblock \doi{10.1093/bib/bbac174}.
\newblock URL
  \url{https://academic.oup.com/bib/article/doi/10.1093/bib/bbac174/6590152}.

\bibitem[Chen et~al.(2021)Chen, Zhang, Yang, Li, and Chen]{acp_adopters:_2021}
Xian-gan Chen, Wen Zhang, Xiaofei Yang, Chenhong Li, and Hengling Chen.
\newblock {ACP}-{DA}: {Improving} the {Prediction} of {Anticancer} {Peptides}
  {Using} {Data} {Augmentation}.
\newblock \emph{Frontiers in Genetics}, 12:\penalty0 698477, June 2021.
\newblock ISSN 1664-8021.
\newblock \doi{10.3389/fgene.2021.698477}.
\newblock URL
  \url{https://www.frontiersin.org/articles/10.3389/fgene.2021.698477/full}.

\bibitem[Geng et~al.(2025)Geng, Luo, Li, Zhang, Zou, Wei, and
  Cui]{acp_adopters:_2025}
Aoyun Geng, Zhenjie Luo, Aohan Li, Zilong Zhang, Quan Zou, Leyi Wei, and Feifei
  Cui.
\newblock {ACP}-{CLB}: {An} {Anticancer} {Peptide} {Prediction} {Model} {Based}
  on {Multichannel} {Discriminative} {Processing} and {Integration} of {Large}
  {Pretrained} {Protein} {Language} {Models}.
\newblock \emph{Journal of Chemical Information and Modeling}, 65\penalty0
  (5):\penalty0 2336--2349, March 2025.
\newblock ISSN 1549-9596, 1549-960X.
\newblock \doi{10.1021/acs.jcim.4c02072}.
\newblock URL \url{https://pubs.acs.org/doi/10.1021/acs.jcim.4c02072}.

\bibitem[Veltri et~al.(2018)Veltri, Kamath, and Shehu]{veltri_deep_2018}
Daniel Veltri, Uday Kamath, and Amarda Shehu.
\newblock Deep learning improves antimicrobial peptide recognition.
\newblock \emph{Bioinformatics}, 34\penalty0 (16):\penalty0 2740--2747, August
  2018.
\newblock ISSN 1367-4803, 1367-4811.
\newblock \doi{10.1093/bioinformatics/bty179}.
\newblock URL
  \url{https://academic.oup.com/bioinformatics/article/34/16/2740/4953367}.

\bibitem[Li et~al.(2022)Li, Sutherland, Hammond, Yang, Taho, Bergman, Houston,
  Warren, Wong, Hoang, Cameron, Helbing, and Birol]{amp_adopters:_2022}
Chenkai Li, Darcy Sutherland, S.~Austin Hammond, Chen Yang, Figali Taho, Lauren
  Bergman, Simon Houston, René~L. Warren, Titus Wong, Linda M.~N. Hoang,
  Caroline~E. Cameron, Caren~C. Helbing, and Inanc Birol.
\newblock {AMPlify}: attentive deep learning model for discovery of novel
  antimicrobial peptides effective against {WHO} priority pathogens.
\newblock \emph{BMC Genomics}, 23\penalty0 (1):\penalty0 77, January 2022.
\newblock ISSN 1471-2164.
\newblock \doi{10.1186/s12864-022-08310-4}.
\newblock URL
  \url{https://bmcgenomics.biomedcentral.com/articles/10.1186/s12864-022-08310-4}.

\bibitem[Geurts et~al.(2006)Geurts, Ernst, and
  Wehenkel]{Extremely_randomized_trees}
Pierre Geurts, Damien Ernst, and Louis Wehenkel.
\newblock Extremely randomized trees.
\newblock \emph{Mach. Learn.}, 63\penalty0 (1):\penalty0 3–42, April 2006.
\newblock ISSN 0885-6125.
\newblock \doi{10.1007/s10994-006-6226-1}.
\newblock URL \url{https://doi.org/10.1007/s10994-006-6226-1}.

\bibitem[Bricken et~al.(2023)Bricken, Templeton, Batson, Chen, Jermyn, Conerly,
  Turner, Anil, Denison, Askell, Lasenby, Wu, Kravec, Schiefer, Maxwell,
  Joseph, Hatfield-Dodds, Tamkin, Nguyen, McLean, Burke, Hume, Carter,
  Henighan, and Olah]{bricken2023monosemanticity}
Trenton Bricken, Adly Templeton, Joshua Batson, Brian Chen, Adam Jermyn, Tom
  Conerly, Nick Turner, Cem Anil, Carson Denison, Amanda Askell, Robert
  Lasenby, Yifan Wu, Shauna Kravec, Nicholas Schiefer, Tim Maxwell, Nicholas
  Joseph, Zac Hatfield-Dodds, Alex Tamkin, Karina Nguyen, Brayden McLean,
  Josiah~E Burke, Tristan Hume, Shan Carter, Tom Henighan, and Christopher
  Olah.
\newblock Towards monosemanticity: Decomposing language models with dictionary
  learning.
\newblock \emph{Transformer Circuits Thread}, 2023.
\newblock
  https://transformer-circuits.pub/2023/monosemantic-features/index.html.

\bibitem[Paulo et~al.(2025)Paulo, Mallen, Juang, and
  Belrose]{DBLP:conf/icml/PauloMJB25}
Gon{\c{c}}alo Paulo, Alex Mallen, Caden Juang, and Nora Belrose.
\newblock Automatically interpreting millions of features in large language
  models.
\newblock In Aarti Singh, Maryam Fazel, Daniel Hsu, Simon Lacoste{-}Julien,
  Felix Berkenkamp, Tegan Maharaj, Kiri Wagstaff, and Jerry Zhu, editors,
  \emph{Forty-second International Conference on Machine Learning, {ICML} 2025,
  Vancouver, BC, Canada, July 13-19, 2025}, Proceedings of Machine Learning
  Research. {PMLR} / OpenReview.net, 2025.
\newblock URL \url{https://proceedings.mlr.press/v267/paulo25a.html}.

\bibitem[OpenAI(2026)]{openai2026gpt55}
OpenAI.
\newblock {GPT-5.5} system card.
\newblock Technical report, OpenAI, April 2026.
\newblock URL \url{https://deploymentsafety.openai.com/gpt-5-5/gpt-5-5.pdf}.

\bibitem[Ro{\c{s}}u and Havelund(2001)]{rosu2001synthesizing}
Grigore Ro{\c{s}}u and Klaus Havelund.
\newblock Synthesizing dynamic programming algorithms from linear temporal
  logic formulae.
\newblock Technical Report 01.15, RIACS, 2001.

\end{thebibliography}
